\documentclass[10pt,twocolumn,letterpaper]{article}

\usepackage[pagenumbers]{cvpr} 

\usepackage{iftex}
\ifPDFTeX\else
  \usepackage{fontspec}
  \defaultfontfeatures{Extension=.otf,UprightFont=*-regular,BoldFont=*-bold,ItalicFont=*-italic,BoldItalicFont=*-bolditalic}
\fi

\usepackage{mathtools}
\usepackage{amsthm}
\usepackage{multirow}
\usepackage{tikz}
\usepackage{array}
\usepackage{algorithm}
\usepackage{algpseudocode}
\usepackage{color, colortbl}

\definecolor{LightGreen}{rgb}{0.56, 0.93, 0.56}
\newcommand{\CC}[1]{\cellcolor{LightGreen}}

\newcommand{\algcomment}[1]{\textcolor{blue}{\textit{#1}}}

\let\parapgraph\paragraph

\newlength{\scoutwrapwidth}
\makeatletter
\newcommand{\scout@wrapsetup}[1]{%
  \setlength{\scoutwrapwidth}{#1}%
  \setlength{\textwidth}{\dimexpr\columnwidth*\number\textwidth/\number\scoutwrapwidth\relax}%
  \renewcommand{\vspace}{\@ifstar\@gobble\@gobble}%
  \centering}
\makeatother
\NewDocumentEnvironment{wrapfigure}{o m o m}
  {\begin{figure}[tb]\csname scout@wrapsetup\endcsname{#4}}{\end{figure}}
\NewDocumentEnvironment{wraptable}{o m o m}
  {\begin{table}[tb]\csname scout@wrapsetup\endcsname{#4}}{\end{table}}

\definecolor{cvprblue}{rgb}{0.21,0.49,0.74}
\usepackage[pagebackref,breaklinks,colorlinks,allcolors=cvprblue]{hyperref}

\MakeRobust{\footnotemark}
\providecommand{\height}{0pt}

\DeclareCaptionTextFormat{scoutsmall}{\let\scriptsize\small#1}
\def\confName{CVPR}
\def\confYear{2027}

\title{%
  \texorpdfstring{%
    \raisebox{-0.2\height}{\includegraphics[height=5ex]{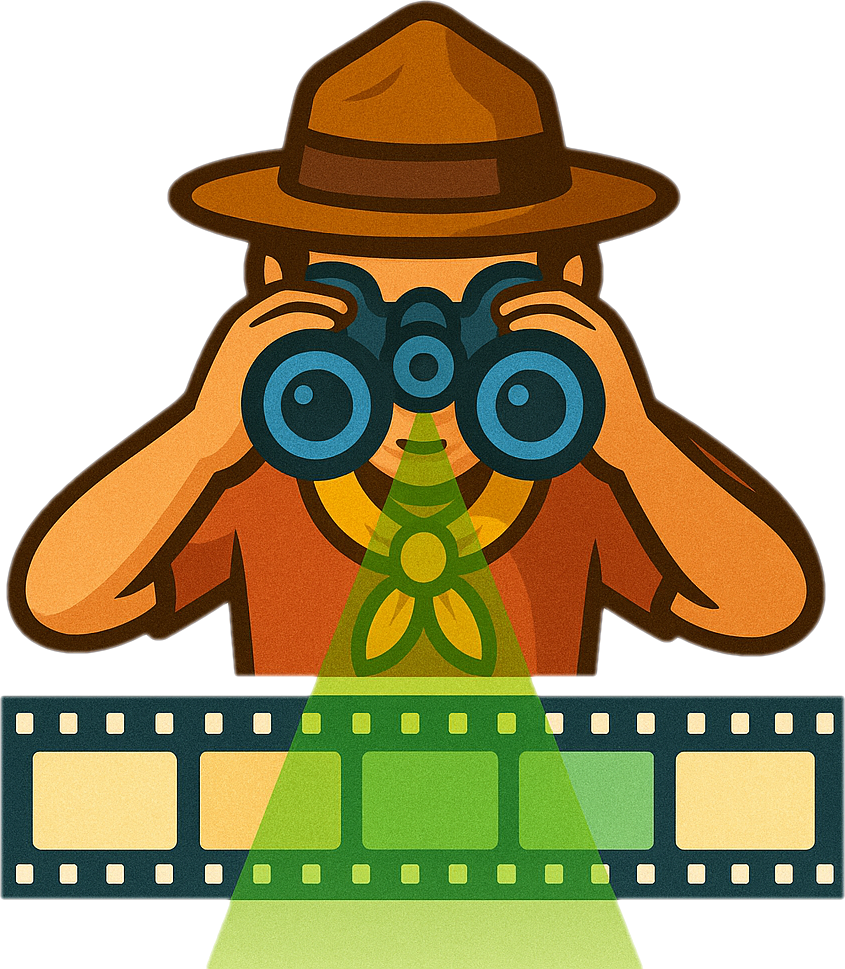}}%
    \hspace{0.5em}SCOUT: Segment Curation for Optimal Understanding of Long-Form Videos%
  }{SCOUT: Segment Curation for Optimal Understanding of Long-Form Videos}%
}

\author{Anay Majee\thanks{Work done as an intern at Dolby Labs.} \footnotemark \qquad
Gauri Jagatap \footnotemark \qquad
Deepak Chandran \footnotemark[3] \qquad
Rishabh Iyer \footnotemark[2] \qquad
Andrea Fanelli \footnotemark[3] \qquad
\\
The University of Texas at Dallas\footnotemark[2] , Dolby Laboratories\footnotemark[3]\\
{\tt\small \{anay.majee,rishabh.iyer\}@utdallas.edu}\footnotemark[2] , 
{\tt\small \{gauri.jagatap,deepak.chandran,andrea.fanelli\}@dolby.com}\footnotemark[3]
}

\begin{document}
\maketitle

\begin{abstract}
  Identifying query-relevant video frames that cover all key concepts has been a key challenge in long-form video understanding.
Particularly for Video Question Answering (VQA), uniform or keyframe sampling techniques have been adopted, which have been shown to capture redundant or irrelevant information under the limited context window of Video LLMs.
We propose \textbf{SCOUT} (\textbf{S}egment \textbf{C}uration for \textbf{O}ptimal \textbf{U}nders\textbf{T}anding), a novel combinatorial (set-based) framework that  models the identification of diverse and query-relevant video information as a \textit{targeted subset selection} problem.
SCOUT employs a two-stage hierarchical approach in VQA - at first, SCOUT performs segment-level inspection of video frames locally to select query-relevant frames. Next, it pools these keyframes across different segments and does a global video-level frame selection, which preserves diversity. SCOUT thus balances both query-relevance and diversity, while capturing both local temporal context and longer global context.
Practically SCOUT is used as a plug-and-play architecture over existing VLLMs under a fixed frame budget showing consistent performance gains of up to 9\%, 1.56\% and 20\% on LongVB, VideoMME and LVBench datasets over vanilla Video LLMs (with uniformly sampled frames) while enabling processing of video frames at $4\times$ higher frame rates over prior methods. This allows us to capture more fine-grained context, while boosting downstream performance on long-form VQA tasks.\looseness-1

\end{abstract}

\section{Introduction}
\label{sec:intro}
\noindent\makebox[\linewidth][c]{\textit{``Hack away at the inessentials'' \textemdash\ Bruce Lee}}

Recent advancements in Multimodal Large Language Models (MLLMs)~\cite{llava, qwen2, vila, sevila} have significantly expanded their capabilities in open-world visual understanding tasks. Extending these powerful models from static images to dynamic video data represents an essential and natural progression, yet poses significant challenges. Videos inherently contain richer and more complex visual content compared to images, involving intricate spatio-temporal dynamics, key information retrieval, summarization, and logical inference. Consequently, various benchmarks~\cite{msrvtt, activitynet, lvbench, longvideobench, mlvu} have been proposed to systematically evaluate the effectiveness of MLLMs in handling video-based tasks.\looseness-1

\begin{figure}[t]
        \centering
        \includegraphics[width=\linewidth]{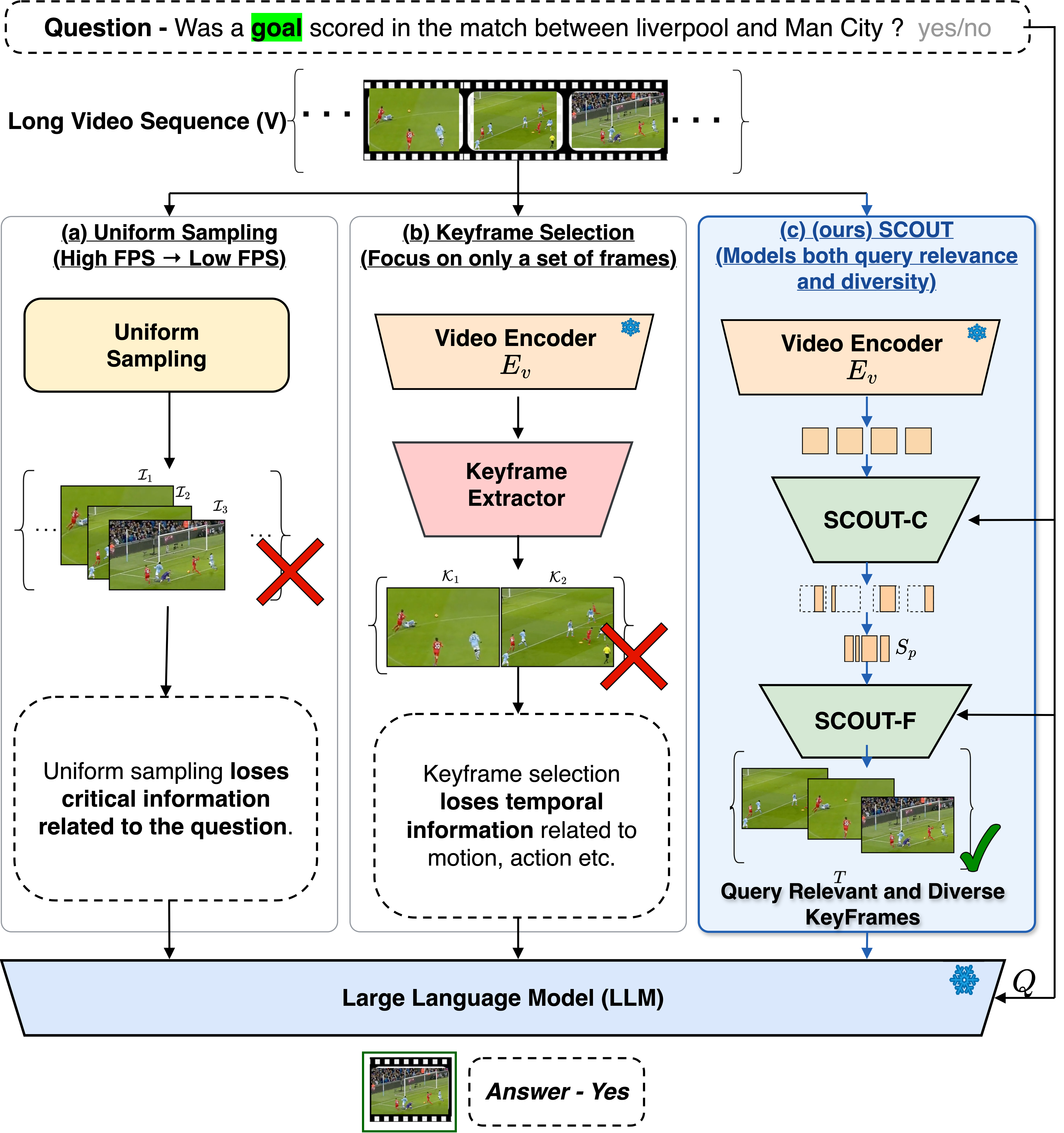}
        \caption{\small \textbf{Our proposed SCOUT framework models both query relevance and diversity} among frames within video segments\footnotemark unlike SoTA approaches which either (a) lose query related information or (b) lose temporal information.}
        \label{fig:title_fig}
        \vspace{-3ex}
\end{figure}

\footnotetext{Images in figures are adapted from SoccerNet~\cite{soccernet}.}

Standard image-based MLLMs typically encode videos (considered a sequence of image frames) into visual tokens~\cite{video_llama, video_llava}, which serve as context for subsequent language model reasoning. However, there are fundamental limitations when adapting this paradigm to long videos. Specifically, \textbf{MLLMs are constrained by a fixed number of visual tokens that they can process simultaneously}~\cite{video_llama, videochat, Qwen2-VL}, which is far fewer than those present in the entire video sequence. Thus, recent techniques have largely relied on summarization through selective frame sampling (keyframe selection)~\cite{efficient_keyframe, keyvideollm, aks}. Adopting simple sampling strategies, such as uniform sampling often results in the \textit{omission of critical information}, adversely impacting the model’s performance on video understanding tasks.\looseness-1

As depicted in \cref{fig:title_fig} and elucidated in previous research, adopting a varied number of pretrained Video LLMs like LLaVA-Video~\cite{llava_video}, Qwen2-VL~\cite{Qwen2.5-VL, Qwen2-VL} etc. coupled with uniform keyframe sampling often under-performs on long videos.
Additionally, \textbf{long videos} (as in \cite{longvideobench, lvbench})  \textbf{such as movies, live sports etc. have an average video length of 30+ minutes sampled at 25 - 30 frames per second} (fps) which cannot be ingested directly into pretrained Video LLMs without downsampling to lower frame rates such as 1 fps to accommodate for token limits~\cite{aks, qframe}.
Finally, \textbf{most video understanding tasks involve actions}~\cite{activitynet, egoschema} (e.g., free-kick in a soccer game, an action sequence in a movie etc.) \textbf{which cannot be captured in a single frame} as depicted in keyframe selection techniques.\looseness-1 

To address the aforementioned pitfalls in Video LLMs we introduce \textbf{SCOUT} (\textbf{S}egment \textbf{C}uration for \textbf{O}ptimal \textbf{U}nders\textbf{T}anding) which bridges the gap between long videos sampled at high frame rates and pretrained video LLMs with limited token capacity.

A major divergence from pre-existing keyframe selection techniques, SCOUT employs a hierarchical two-stage approach to keyframe selection. In the first stage, SCOUT inspects video frames locally, at a segment-level and selects frames relevant to the given query, while preserving local context. Next, we pool these keyframes across different segments and do a global video-level frame selection, which preserves diversity. Our framework therefore balances both query-relevance and diversity of representation, while capturing both local temporal context and longer global context.

To achieve this, SCOUT introduces a novel combinatorial (set-based) subset selection~\cite{orient, killamsetty_automata} problem exploiting the inherent property of videos being a collection of frames (arranged sequentially). 
This enables us to adopt submodular functions~\cite{fujishige}, which are a family of set functions modeling cooperation~\cite{submod_cooperation} when minimized, and diversity~\cite{submod_diversity} when maximized under theoretical guarantees (discussed further in \cref{sec:submod_prelims}). 

Formally, in the first stage, we segregate the video frames into multiple segments and model query (question) relevance which selects the \textbf{most relevant frames per segment for answering the query} (referred to as SCOUT-Coarse (C) in \cref{sec:scout_c}) by maximizing the submodular mutual information between the segment embeddings and the query embedding. 

Then, in the second stage, we pool the keyframes across all segments and model frame diversity to select the most diverse frames (referred to as SCOUT-Fine (F) in \cref{sec:scout_d}). This effectively reduces the token count due to redundant frames. We evaluate our methods on both long and short video benchmarks like LongVideoBench~\cite{longvideobench}, VideoMME~\cite{videomme} and LVBench~\cite{lvbench} towards three key contributions -\looseness-1

\begin{itemize}[leftmargin=*]
    \item SCOUT which is \textbf{a novel two-stage keyframe selection} technique, that adopts a \textbf{combinatorial formulation}
    \begin{itemize}
        \item SCOUT-C (Coarse) maximizes Submodular Mutual Information (SMI) between frame and query embeddings at segment-level, selecting only frames that are most relevant to the query, while using purely local temporal context within a segment. We pool the keyframes from SCOUT-C across different segments, to pass to SCOUT-F.\looseness-1
        \item SCOUT-F (Fine) shrinks the selected frame pool further by mining the most diverse set of frames from the ones selected by SCOUT-C, further reducing the number of video frames input to downstream LLMs while retaining the most informative ones relevant to answering the query.\looseness-1
    \end{itemize}

    \item The two-stage keyframe selection technique allows SCOUT to process long videos at 4$\times$ higher frame rates (4 fps over 1 fps) over recent State-of-the-Art (SoTA) approaches without compromising on model performance allowing us to address the information bottleneck in standard key-frame selection pipelines.\looseness-1
    
    \item SCOUT is a plug-and-play approach that can adapt to any VQA model at minimal added computational complexity (enabling single GPU application).\looseness-1

    \item Our framework achieves performance gains in VQA accuracy of up to 9\%, 1.56\%, 20\% on LongVideoBench, VideoMME and LVBench datasets respectively, when compared to uniform sampling at the same frame rate. SCOUT also improves over state-of-the-art key-frame selection technique AKS in some settings, while being competitive on others.\looseness-1

\end{itemize}

\section{Related Work}
\label{sec:related_work}
\paragraph{Multimodal Large Language Models (MLLMs)} - Traditionally, multimodal LLMs have been designed to learn correspondences between visual and textual information~\cite{clip, blip, sevila}, aligning them in the same embedding space. 
Although most early works focus on image-text alignment, a recent surge in Video MLLMs have been observed. 
Particularly, models like Video-Chat~\cite{videochat}, Video-LLaVA~\cite{video_llava}, Video-ChatGPT~\cite{Maaz2023VideoChatGPT}, Video-Llama~\cite{video_llama} family etc. have adopted a multimodal instruction tuning based approach to adapt existing vision and language encoders for video understanding tasks (videos being treated as a temporal sequence of image frames). Contemporary research has also attempted to integrate auxiliary signals~\cite{video_llama2, video_llama3, raven} such as audio, lidar etc. into the learning process of MLLMs further boosting performance from previous SoTA methods.
Resource efficiency and adaptability have become significant considerations in video understanding. While \cite{mvadapter} efficiently fine-tunes pretrained Video Language Models (VLMs) via lightweight adapters tailored for video-text retrieval tasks, \cite{merv} ensembles embeddings from multiple video encoders to capture fine-grained spatial information from videos. On the other hand, \cite{MobileVideoGPT} also demonstrates resource efficiency, offering effective solutions optimized for mobile platforms with minimal computational requirements.
Unfortunately, all the above models operate with fixed token capacity thus losing a lot of information when image frames are subsampled to fit the context window of the LLM. This problem is worsened in long videos ($\geq$ 30 mins) in the presence of needle-in-the-haystack and perceptual questions as demonstrated in \cite{longvideobench, videomme}.
To mitigate this issue methods like LEGO \cite{groundinggpt} and Moment Sampling \cite{chasmai2025momentsamplingvideollms} proposed moment retrieval (retaining key information based on the question), PG-Video-LLaVA~\cite{munasinghe2023PGVideoLLaVA} proposed video grounding etc. but the challenge persists in long-videos~\cite{longvu, aks}.
Finally, efficient keyframe selection has emerged to be a crucial and cost effective method wherein methods such as~\cite{keyvideollm} utilize CLIP-based text-video similarity metrics to selectively choose frames closely aligned to query semantics, achieving substantial data compression.\looseness-1

\paragraph{Multimodal Long Video Understanding} - As mentioned earlier, long-video understanding is particularly challenging due to the large number of video tokens exceeding the budget of most MLLMs. 
Methods like Qwen2-VL~\cite{Qwen2-VL}, Qwen2.5-VL~\cite{Qwen2.5-VL}, LLaVA-Video~\cite{llava_video} etc. have attempted to tackle this by increasing the context window allowing higher number of input video tokens over existing methods. However, these methods tend to be \textit{computationally expensive} for deployment on edge devices.
On the contrary MovieChat~\cite{moviechat} employs memory banks for compressing and preserving video tokens overcoming the compute costs. Similarly, MA-LMM~\cite{malmm}, VideoStreaming~\cite{videostreaming} etc. convert image tokens to text like representations (through a Q-former~\cite{blip}) allowing the model to adopt a smaller LLM, further minimizing compute costs.
Very recently LongVLM~\cite{longvlm} introduced token merging in the training loop while LongVU~\cite{longvu} introduces both spatial and temporal compression by removing segments in videos which do not have query relevant information. Video-XL~\cite{video_xl} performs dynamic video compression which tailors the compression resolution based on information density across various video time intervals.
Continuing on the idea of keyframe selection \cite{aks, buch2025flexible, qframe} attempt to identify the most significant frames as a preprocessing step.
Most of these methods rely solely on token similarity between the visual and text tokens, and often require downsampling the video to fit on-prem compute bottlenecks.
Additionally, these approaches do not explicitly preserve the temporal context often necessary for action based understanding tasks.\looseness-1

\section{Method}
\subsection{Problem Formulation}
\label{sec:prob_def}
Given a video $V \in \mathbb{R}^{N \times W \times H \times C}$, where $N$ is the number of frames in $V$, a Video Large Language Model (VLLM) attempts to predict the answer $A_{\text{test}}$ to a downstream question $Q$ (alternatively referred to as \textit{query}) s.t. $A_{\text{test}} \sim P(A_{\text{test}} | q, v; \theta)$. Here, $q$ and $v$ represents the query embedding of $Q$ and frame embeddings of $V$. Any standard VLLM consists of a Video encoder $E_V$, a text encoder $E_Q$ and a downstream LLM (with parameters $\theta$) for task specific generations. 
Particularly for reasoning tasks (our key focus) the question $Q$ when encoded by $E_Q$ produces $N_Q$ tokens whereas the video $V$ is encoded into $N_V$ tokens by a video encoder $E_V$, s.t. $N_Q + N_V \leq N_C$. Since each selected frame is encoded into $t_f$ visual tokens, the frame budget is $\mathtt{K} = \lfloor (N_C - N_Q)/t_f \rfloor$.
$N_C$ represents the context length of the LLM decoder (used to generate $A_{\text{test}}$). 
Particularly in long videos with high frame rates (fps) the value of $N_V \gg N_Q$ requiring us to develop innovative sampling techniques to reduce the number of video tokens to fit the context window of the VLLM.\looseness-1

\subsection{Preliminaries: Submodularity}
\label{sec:submod_prelims}
Submodular functions~\cite{fujishige} are combinatorial (set) functions exhibiting a natural diminishing returns property. 
Specifically, a set function \( f: 2^\mathcal{V} \rightarrow \mathbb{R} \), defined over a ground set \(\mathcal{V}\), is submodular if it satisfies the inequality \( f(A_i) + f(A_j) \geq f(A_i \cup A_j) + f(A_i \cap A_j) \) for all subsets \( A_i, A_j \subseteq \mathcal{V} \). 
These functions have been extensively adopted in areas such as data subset selection~\cite{killamsetty_automata, prism, jain2023efficient}, active learning~\cite{wei15_subset, talisman, Beck2021EffectiveEO, Kaushal_2019}, and video summarization~\cite{vid_sum_2019, kaushal2019framework, kaushal2021vid_summary}.
Traditionally, subset selection tasks have been modeled as discrete optimization problems through submodular maximization~\cite{iyer2021generalized, bilmes2022submodularity} under a knapsack constraint~\cite{Nemhauser1978}. This can be fairly approximated with a $(1 - e^{-1})$ constant factor guarantee using greedy optimization techniques~\cite{Nemhauser1978,Mirzasoleiman2015lazierthanlazy}. Interestingly, recent approaches \cite{score, smile} have also applied combinatorial functions as learning objectives in continuous optimization problems. 
Maximizing a submodular function $f(A)$ like Facility-Location, Graph-Cut etc. promotes selection of representative / diverse examples (depending on the choice of $f$) within a set $A$~\cite{iyer2021submodular,iyer2021generalized,bilmes2022submodularity}. 
Given these underlying properties, we adopt the \textit{Submodular Mutual Information} (SMI, referred to as $I_f$) which given a ground set $\mathcal{V}$ and two distinct sets $A_i$ and $A_j$ models the information overlap between two sets~\cite{iyer2021submodular, prism} serving as a measure of \textit{similarity/cooperation} between them, expressed as $I_f(A_i; A_j) = f(A_i) + f(A_j) - f(A_i \cup A_j), \forall A_i, A_j \subseteq \mathcal{V}$.
We use this formulation in modeling of query relevance and diversity in SCOUT to improve understanding of long videos discussed in \cref{sec:scout_method}.\looseness-1




\begin{figure*}[t]
        \centering
        \includegraphics[width=0.75\textwidth]{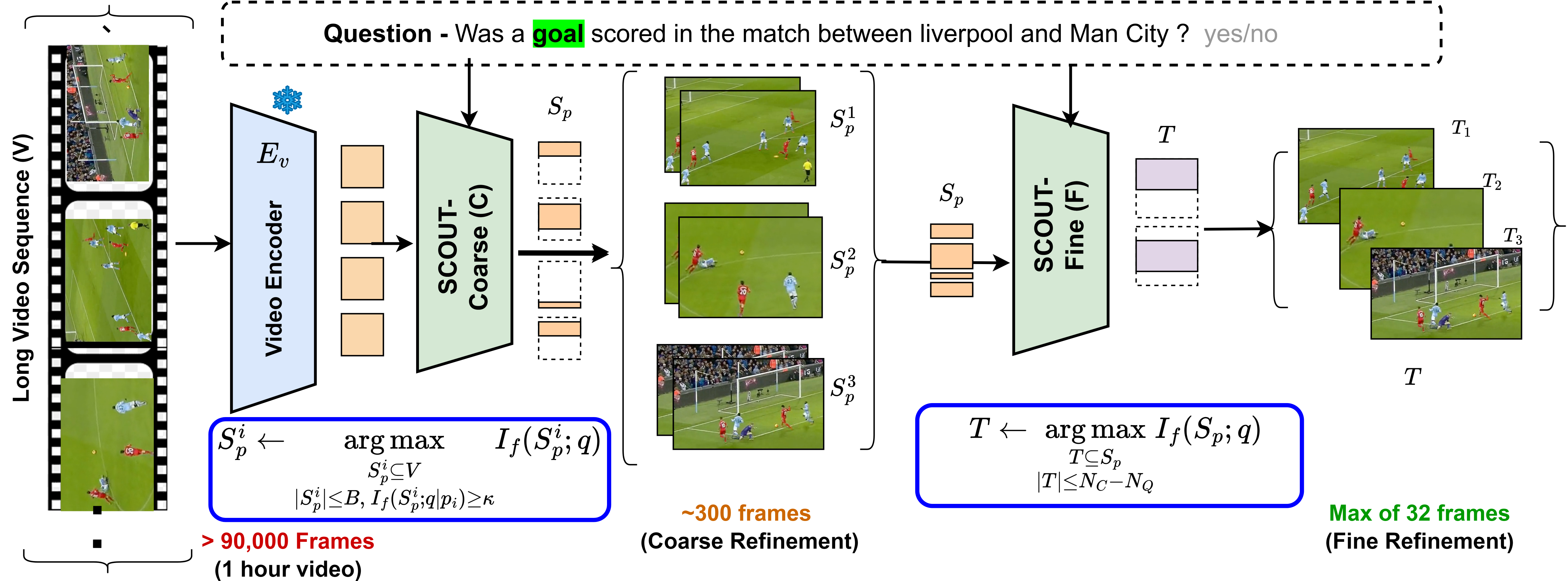}
        \caption{\small \textbf{The proposed SCOUT framework} showing the hierarchical subset selection framework in long video understanding. SCOUT adopts a coarse and fine frame refinement technique to jointly model both query relevance and coverage in long videos.\looseness-1}
        \vspace{-2ex} 
        \label{fig:scout_main}
\end{figure*}

\subsection{
    \texorpdfstring{%
    \raisebox{-0.2\height}{\includegraphics[height=4ex]{Figures/images/SCOUT_logo.png}}%
    \hspace{0.5em}SCOUT: Segment Curation for Long-Form Video Understanding%
    }{SCOUT: Segment Curation for Long-Form Video Understanding}
}
\label{sec:scout_method}

As discussed in \cref{sec:related_work}, a key precursor for video understanding tasks lies in the information (video frames and text query) provided as input. 
Although \textbf{query relevance} and concept \textbf{coverage} remain key aspects in video understanding (as shown in~\cite{longvu, aks, buch2025flexible}), long videos additionally require precise coverage of key events, understanding of event sequences, as well as a high-level understanding of the entire video.
The principal hurdle towards achieving the aforementioned goal is the fixed context window $N_C$ of the VLLM forcing recent approaches to either subsample the input video at lower frame rates (losing critical information) or key-frame selection (losing high-level understanding).\looseness-1


To circumnavigate these challenges, we introduce \textbf{SCOUT} (\textbf{S}egment \textbf{C}uration for \textbf{O}ptimal \textbf{U}nders\textbf{T}anding) which diverges from popular key-frame~\cite{keyvideollm, aks} extraction methods by introducing a hierarchical two stage framework modeling the \textit{scout}ing of relevant video information as a targeted subset selection problem (conditioned upon the query $Q$).
We draw inspiration from the tradition of systematic literature reviews, where researchers must first cast a wide net for coarse pooling of relevant works followed by a rigorous, fine-grained relevance and faithfulness analysis to uncover salient insights.
SCOUT exploits the naturally existent combinatorial property in videos (expressed as a set of frames $V = \{I_1, I_2, \cdots I_{|V|}\}$ where $I$ represents a frame) to be the first approach to introduce Submodular Mutual Information (SMI as discussed in \cref{sec:submod_prelims}) functions for selecting frame information relevant to answering $Q$ in two stages as shown in \cref{alg:scout_algo} -

\begin{wrapfigure}{R}{0.55\textwidth}
\vspace{-15pt} 
\begin{minipage}{\linewidth}
\begin{algorithm}[H]  
\caption{The SCOUT algorithm} \label{alg:scout_algo}
\begin{algorithmic}[1]
\Require A Video $V$, query $Q$, context window of LLM $N_C$, No. of text tokens $N_Q$, visual tokens per frame $t_f$ (frame budget $\mathtt{K} = \lfloor (N_C - N_Q)/t_f \rfloor$), Max. number of frames per segment $M$, Target Video FPS $T_{fps}$

\State \algcomment{/** Split video into segments **/}
\State $V \leftarrow \text{SUB-SAMPLE}(V, T_{fps})$
\State $N_p = \lceil \frac{|V|}{M}\rceil$
\State $V = \{P_1, \cdots, P_{N_p}\} \text{ , s.t. } \forall_i |P_i| = L, N_p = \lceil |V| / L \rceil$
\State \algcomment{/** Apply SCOUT-C on each Partition **/}
\State $S_p \leftarrow \phi$
\For{\(i = 1, 2, \ldots, N_p\)}
    \State \algcomment{/** Encode video frames and query **/}
    \State $p_i \leftarrow E_V(P_i, \theta_V)$
    \State $q \leftarrow E_Q(Q, \theta_Q)$
    \State \algcomment{/** Coarse Selection in SCOUT-C **/}
    \State $S_p^i \leftarrow \underset{\substack{S_p^i \subseteq V \\ |S_p^i| \leq B, \text{ } I_f(S_p^i;q | p_i) \geq \kappa }}{\arg\max} I_f(S_p^i; q)$
    \State $S_p \leftarrow S_p \cup S_p^i$
\EndFor

\State \algcomment{/** Extract frame features from $S_p$**/}
\State $s_p = E_V(S_p, \theta_V)$

\State \algcomment{/** SCOUT-F in frames in $S_p$ **/}
\State $T \leftarrow \underset{\substack{T \subseteq S_p \\ |T| \leq \mathtt{K}}}{\arg\max} I_f(T; q)$

\State \Return $T$

\end{algorithmic}
\end{algorithm}
\end{minipage}
\vspace{-15pt} 
\end{wrapfigure}

\begin{itemize}[leftmargin=*]
    \item \textbf{SCOUT-C} refers to a \textit{Coarse} query-focused video summarization applied on dynamically created partitions of $V$ based on its duration (as discussed in \cref{sec:scout_c}). Through a novel Adaptive Greedy maximization approach discussed in \cref{alg:inference} SCOUT-C selects frames that encode high relevance when conditioned on the query $Q$, and this operation is performed segment-wise. The dynamic splitting of long videos reduces the peak memory required during selection, a key advantage in long-video understanding.\looseness-1
    
    
    \item \textbf{SCOUT-F} emphasizes on the fact that "not all frames contain meaningful information" and can constraint redundant or irrelevant frames. SCOUT-F performs a fine-grained refinement of video frames selected in SCOUT-C ensuring frame diversity (coverage) alongside query relevance. Unlike SCOUT-C, the combinatorial selection in SCOUT-F operates under a fixed budget (knapsack constraint~\cite{Nemhauser1978}) $\texttt{K} = \lfloor (N_C - N_Q)/t_f \rfloor$ based on the available context window of the downstream LLM. We elucidate this formally in \cref{sec:scout_d}.\looseness-1

\end{itemize}

As shown in \cref{fig:scout_main} SCOUT is applied as a \textbf{training free, plug and play} module during inference, processing long videos at up to 4$\times$ higher frame rates over existing methods while mining rich query-relevant and diverse video frames.\looseness-1

\subsection{SCOUT-C}
\label{sec:scout_c}
Following the core intuition of "systematic literature review", SCOUT-C (Coarse) ensures that irrelevant frames in an input video are weeded out early on in the selection process. 
Particularly for long videos~\cite{longvideobench} number of video frames are often significantly larger than the context window, $|V| \gg N_C$ containing $\sim$90K frames (3600s at 25 fps) constituting a critical compute overhead. This requires subsampling the input video at a very low frame rate causing an information bottleneck for downstream task.

\paragraph{Modeling Segment Level Query-Relevance} - At first, SCOUT-C dynamically splits the input video $V$ into $N_p$ partitions of equal length $L$, s.t. $V = P_1 \cup P_2 \cup \cdots \cup P_{N_p}$ (\cref{alg:scout_algo}, line 3). 
The number of partitions $N_p$ scales linearly with the increase in $|V|$ with longer videos having more partitions over shorter ones. Here, $M$ acts as a hyper-parameter indicating the maximum number of frames per partition and is set based on the available compute infrastructure.
Now, for every $P_i$ we employ a vision language model (for example BLIP~\cite{blip}) to encode image frames in each $P_i$ using its Vision Encoder $E_V$ (line 9 in \cref{alg:scout_algo}).
Finally, for each $P_i \in P$, $i \in [1, N_p]$ and $|P| \leq |V|$ we select a subset of frames $S_p^i \subseteq P_i$ which maximizes the SMI between the frames embeddings in $P_i$ and the query $q$ as shown in line 12 of \cref{alg:scout_algo}. Here, $q = E_Q(Q)$ indicates the embedding of the query $Q$ and $B$ indicates the maximum frame budget for each partition.
From the discussion in \cref{sec:submod_prelims} maximizing SMI ensures embedding similarity between instances in $Q$ and $S_p^i$. Thus, \textbf{the selected frames in $S_p^i$ model query relevance}. 
Note, we model interactions between embeddings in $V$ (frame level) and $Q$ required to compute $I_f$ by employing the BLIP Image Text Matching (ITM) scores computed from its open-source implementation.\looseness-1

\parapgraph{Adaptive Greedy Optimization} - Similar to existing works~\cite{prism, talisman, orient} in subset selection maximization of SMI functions is generally performed using greedy algorithms like Naive Greedy~\cite{Nemhauser1978}.
Unfortunately, such algorithms operate on a fixed budget where a small budget hurts \textit{contextual} (questions that rely on frames spread across a reasonable timeline of the video feed) questions while a large budget hurts \textit{event} based questions (questions that rely on a very small subset of frames).
Thus applying Naive Greedy in SCOUT-C as shown in \cref{fig:skewedframescomparison} (b) results in selection of irrelevant video frames alongside relevant ones degrading downstream performance.  

To this end, we introduce the \textsc{AdaptiveGreedy} algorithm in \cref{alg:inference} which builds upon Greedy maximization~\cite{Nemhauser1978, fast_submod_max} of submodular functions technique and injects a threshold $\kappa$ on the marginal gain (line 8) which follows an exponentially decaying pattern as more and more frames are added to the selected pool.
As shown in \cref{fig:skewedframescomparison}(c) for the same video, adopting \textsc{AdaptiveGreedy} retains in $S_p^i$ the image frames from each partition $P_i$ that have information gain greater than $\kappa$. This ensures that only highly relevant frames are retained in $S_p^i$.
The value of $\kappa$ varies for each video $V$ in the dataset and is a fraction $\alpha$ of the information gain in the first selected element during greedy selection (line 5 in \cref{alg:inference}) defined as: 
\vspace{-2ex}
\[
 \kappa = 
  \begin{cases} 
   -\infty & \text{if } k = 1 \\
   \alpha \cdot I_f(I_1; q | S_p^k)       & \text{if } k > 1
  \end{cases}
\]
\vspace{-0.5ex}

Here, $k$ denotes the greedy iteration and $I_1$ is the first selected frame in $S_p^i$. Note, as discussed in \cite{Nemhauser1978} the first selected element $I_1$ bears the largest relevance towards answering the query embedding $q = E_Q(Q)$. Further, as shown in lines 5,6 in \cref{alg:inference} submodular maximization (both Naive and Adaptive greedy) inherently \textbf{ensures omission of redundant frames in $S_p^i$ modeling diversity} (since submodular functions demonstrate the law of diminishing marginal returns). 

\begin{wrapfigure}{r}{0.55\textwidth} 
\vspace{-15pt} 
\begin{minipage}{\linewidth}
\begin{algorithm}[H]  
    \caption{Adaptive Greedy Maximization}
    \label{alg:inference}
    \begin{algorithmic}[1]
    \Require Partition Frames $P_i$, query embedding $q$, Max. selection budget $B$, threshold fraction $\alpha$.
    \State \textbf{Procedure} \textsc{AdaptiveGreedy}($q$, $P_i$, $B$, $\alpha$)
        \State $S_p^i \gets \emptyset$ \algcomment{\# Initialize the selected subset}
        \State $\text{best\_gain} = 0$, $\kappa = -\infty$
        \For{$i = 1, 2, \ldots, B \text{ and } \text{best\_gain} \geq \kappa$}  
            \State $v^* \gets \arg\max_{v \in P_i \setminus S_p^i} I_f(S_p^i \cup \{v\}; q) - I_f(S_p^i; q)$
            \State $\text{best\_gain} = I_f(S_p^i \cup \{v^*\}; q) - I_f(S_p^i; q)$
            \If{$i == 1$}
                \State $\kappa \gets \alpha \cdot \text{best\_gain}$ \algcomment{\# First Element gain}
            \ElsIf{$\text{best\_gain} < \kappa$}
                \State $\text{break}$ \algcomment{\# Terminate the selection process}
            \EndIf
            \State $S_p^i \gets S_p^i \cup \{v^*\}$ 
        \EndFor
        \State \textbf{return} $S_p^i$ 
    \State \textbf{End Procedure}
    \end{algorithmic}
\end{algorithm}
\end{minipage}
\vspace{-15pt} 
\end{wrapfigure}

\subsection{SCOUT-F}
\label{sec:scout_d}
Although SCOUT-C mines query relevant frames from each video segment, it does not ensure relevance and diversity across partitions resulting in a large number of redundant and irrelevant frames in the selected pool.
SCOUT-Fine (F) as the name suggests employs a fine grained refinement of video frames from the selected subset $S_p \subseteq V$ of video frames in SCOUT-C, where $S_p = S_p^1 \cup \cdots \cup S_p^i \cup \cdots S_p^{N_p}$ and $|S_p| << |V|$.
Similar to SCOUT-C, SCOUT-F adopts a combinatorial targeted selection approach to select a subset $T$ which maximizes the SMI between the frame embeddings in $S_p$ and the query embedding $q = E_Q(Q)$. 
However, contrary to SCOUT-C the context window $N_C$ of the downstream LLM is predetermined, allowing us to adopt a cardinality constraint $\mathtt{K} = \lfloor (N_C - N_Q)/t_f \rfloor$ during greedy maximization. Here, $N_Q$ is the number of tokens in the query $Q$ and $t_f$ is the number of visual tokens per frame.
Thus, \textbf{SCOUT-F ensures the selection of query relevant and diverse video frames} in $T$ which perfectly fits the context window of the downstream LLM.
Note, SCOUT-F reuses the BLIP~\cite{blip} ITM scores computed in SCOUT-C for the mined frames $S_p$ increasing the efficiency of SCOUT.
This is clearly shown in \cref{fig:skewedframescomparison} (d,e) where we contrast frames selected by recent key-frame selection method AKS~\cite{aks} vs. SCOUT. AKS selects diverse yet several irrelevant frames whereas SCOUT selects a small number of highly relevant frames.

\begin{wraptable}{r}{0.55\textwidth}
    \vspace{-30pt} 
    \caption{\textbf{Instantiations of SCOUT} by varying underlying submodular function $f$. Given two sets $A$ and $Q$ we employ the SMI function $I_f$. Here, $A$ and $Q$ are substituted with sets as needed in the formulation of SCOUT ($V$ being the ground set and $A \subseteq V$). $s_{ij}$ represents the similarity kernel.\looseness-1}
    \label{tab:mi_overview}
    \centering
    {\scriptsize 
        \begin{tabular}{l | c}
            \toprule
            \textbf{Selection Function}  & \textbf{Instances of $I_f(A, Q)$} \\
            \midrule
            SCOUT-GCMI & $ 2 \lambda \sum_{i \in A} \sum_{j \in Q} s_{ij}$ \\
             & \\
            SCOUT-FLMI & $\sum_{i \in Q}{\underset{j \in A}{\max}} s_{ij}  + \lambda\sum_{i \in A} {\underset{j \in Q}{\max}} s_{ij} $ \\   
            \bottomrule
        \end{tabular}
    }
    \vspace{-15pt} 
\end{wraptable}

\section{Experiments}
To evaluate the contributions of SCOUT, we adopt the standard evaluation toolkit LMMs-Eval~\cite{lmms-eval} and conduct experiments on three benchmark datasets with diverse video content and lengths.
\vspace{-2ex}

\begin{table*}[t]
    \centering
    \caption{\textbf{Evaluation on different long video benchmarks} such as LVBench, VideoMME, and LongVideoBench, categorized among closed-source and open-source video LLMs.$\dagger$ Results are curated from individual articles.\looseness-1}
    \label{tab:main_table}
    {\scriptsize 
    \begin{tabular}{l|cc|ccc|c}
    \toprule
    \textbf{Model} & \textbf{\#Frame} & \textbf{Size} & \textbf{LVBench} & \textbf{VideoMME} & \textbf{LongVideoBench} & \textbf{Avg.} \\
    \hline \hline
    \multicolumn{7}{c}{\textbf{Closed-source Models}} \\ \midrule
    GPT-4o            & 256 & - & 34.7 & 71.9 & 66.7 & 57.8 \\
    Gemini-1.5-pro    & 256 & - & 33.1 & 75.0 & 64.0 & 57.4 \\
    Gemini-1.5-Flash  & 256 & - & - & 70.3 & 61.6 & - \\
    \hline
    \multicolumn{7}{c}{\textbf{Open-source Models}$^\dagger$} \\\midrule
    mPLUG-Owl3~\cite{mplugowl}      & 128 & 7B & 43.5 & 59.3 & 52.1 & 51.6 \\
    NVILA~\cite{nvila}              & 256 & 8B & -- & 64.2 & 57.7 & - \\
    VideoLLaMA2~\cite{video_llama2} & 16 & 7B & - & 47.9 & - & - \\
    VideoLLaMA3~\cite{video_llama3} & 180 (max) & 7B & 45.3 & 66.2 & 59.8 & 57.1 \\
    Aria~\cite{aria}                & - & 8$\times$3.5B & -- & 67.6 & 65.3 & - \\
    Oryx-1.5~\cite{oryx}            & - & 32B & 30.8 & 67.3 & 62.0 & 53.4 \\
    Video-XL~\cite{video_xl}        & 128/256 & 7B & -- & 55.5 & -- & - \\
    LongVU~\cite{longvu}            & 1 fps   & 7B & -- & 60.6 & -- & - \\
    SF-LLaVA-1.5~\cite{slowfast}    & 128 & 7B & 45.3 & 63.9 & 62.5 & 57.2 \\ 
    BIMBA-LLaVA~\cite{bimba}        & 128 & 7B & - & 64.6 & 59.5 & - \\
    \midrule
    MERV~\cite{merv}       & \multirow{2}{*}{32 (4 fps)} & \multirow{2}{*}{7B} & 30.3     &  36.3   & 35.3 & 34.0 \\
    \text{      } + SCOUT  &                     &                     &    \textbf{32.1} &  \textbf{37.2}   & \textbf{38.4} & \textbf{35.9} \\ \hline
    Qwen2-VL~\cite{Qwen2-VL}   & 32 (4 fps) & \multirow{3}{*}{7B} & 38.0 & 57.8 & 55.3 & 50.4 \\
    \text{      } + QFrame~\cite{qframe}  & 44 &  & - & 58.3 & 58.4 & - \\ 
    \text{      } + SCOUT (ours)  & 32 (4 fps) &  & \textbf{45.7} & \textbf{58.7} & \textbf{60.3} & \textbf{54.9} \\ \hline
    LLaVA-OV~\cite{llava_ov}   &  \multirow{2}{*}{32 (4 fps)} & \multirow{2}{*}{7B} & 38.7 & \textbf{57.7} & 55.5 & 50.6 \\
    \text{      } + SCOUT (ours) &  &  & \textbf{43.4} & 56.4 & \textbf{58.0} & \textbf{52.6} \\ \hline
    LLaVA-Video~\cite{llava_video}   & \multirow{2}{*}{32 (4 fps)} & \multirow{2}{*}{7B} & 43.4 & \textbf{61.7} & 58.9 & 54.6 \\
    \text{      } + SCOUT (ours) &  &  & \textbf{45.0} & 59.0 & \textbf{61.1} & \textbf{55.0} \\
    \bottomrule
    \end{tabular}}%
\end{table*}


\paragraph{Datasets} - Our experiments focus on three challenging benchmarks for long video understanding: LongVideoBench (also referred as LongVB)~\cite{longvideobench}, VideoMME~\cite{videomme} and LVBench~\cite{lvbench}. 
Videos in LongVB range from 8s-60 mins (with 1337 question-answer pairs) whereas videos in VideoMME range from 1 min to 60 mins (2700 question-answer pairs). LVBench stands out as a dataset with critically large videos with average duration of 1 hour (1549 question-answer pairs). Evaluating across all these datasets encompasses both long and short video understanding alongside event-based, contextual and relationship based questions. 
Note, to emphasize the role of visual information we omit the video subtitles (similar practice adopted in SoTA approach AKS~\cite{aks}) during question answering. 
We provide additional details on datasets in the Supplementary material.\looseness-1

\paragraph{Implementation Details} - We benchmark our method against three contemporary \textit{open-source} video-based MLLMs - Qwen2-VL~\cite{Qwen2-VL}, LLaVA-OV~\cite{llava_ov} and LLaVA-Video~\cite{llava_video}. Due to limited compute availability we limit the size of downstream models to 7B parameters. Additionally, we also contrast against \textit{closed source} models like GPT-4V, Gemini-1.5-pro etc. as shown in \cref{tab:main_table}.
This ensures diversity in model architectures, data ingestion pipelines etc. required to establish the plug-and-play design in SCOUT. More details on adopted models are provided in the Supplementary material.\looseness-1

SCOUT adopts a BLIP~\cite{blip} based vision ($E_V$) and language ($E_Q$) encoder, particularly the Image-Text-Matching (ITM) model which given an input video $V$ and query $Q$ returns the relevance scores of each frame in $V$ towards answering $Q$. 
Since the returned scores are in the range of [0,1] we use this as an efficient alternative to similarity kernels required during submodular optimization in SCOUT.
For SCOUT-C the maximum number of frames per partition is set to $M = 400$ with no overlapping partitions and an $\alpha = 0.6$ for the \textsc{AdaptiveGreedy} algorithm. 
To prevent explosion in memory usage we add a budget constraint of $\mathtt{B} = 100$ in SCOUT-C in addition to the \textsc{AdaptiveGreedy} technique.
SCOUT-F on the other hand uses a knapsack constraint with a fixed frame budget $\mathtt{K} = 32$ in alignment with recent methods in the domain~\cite{buch2025flexible, aks}. 
Other hyper-parameters are tuned for specific datasets.
Our framework was developed over the publicly available repository of MERV~\cite{merv} with experiments conducted on 4$\times$NVIDIA-A100 (80GB) GPUs to reduce time budget. However, for inference on each long video ($\sim$60 mins) a single NVIDIA-V100 (12GB) GPU is sufficient making SCOUT a very memory efficient technique for deployment in single GPU applications.\looseness-1


\subsection{Benchmark Evaluations}
\vspace{-2ex}
\noindent \paragraph{Quantitative Results} - To establish SCOUT as a light-weight, plug-and-play framework to improve long-video understanding capabilities of existing VLLMs we conduct experiments on three VLLMs in \cref{tab:main_table} namely, Qwen2-VL, LLaVA-OV and LLaVA-Video.
For every video $V$ we first subsample the video to 4 fps (see \cref{sec:ablation}) followed by templating the video $v = E_V(T)$ and query $q = E_Q(Q)$ tokens into the VLLM prompt. Here, $T$ represents the discrete subset of video frames selected through SCOUT as described in \cref{sec:scout_method}. 
As observed in \cref{tab:main_table}, introduction of SCOUT over uniform sampling (commonly adopted method) as pre-processing step in VLLMs improves performance on long-video understanding benchmarks by up to \textbf{7.7} points in Qwen2-VL-7B (on LVBench), \textbf{4.7} points in LLaVA-OV-7B (for LVBench) and \textbf{2.2} points in LLaVA-Video (in LongVB), establishing the benefits of SCOUT's hierarchical architecture (refer \cref{sec:scout_c} and \cref{sec:scout_d}). Additionally, SCOUT demonstrates superior average performance (across three datasets) over 3/3 VLLMs (Qwen2-VL-7B, LLaVA-OV-7B and LLaVA-Video-7B) under constant frame budget $T = 32$.
Note, that introduction of SCOUT often boosts model performance comparable to and often surpassing training based models like BIMBA~\cite{bimba} with fewer input frames (32 in our case).\looseness-1
\vspace{-2ex}

\noindent \paragraph{Qualitative Results} - \Cref{fig:skewedframescomparison}(d, e) contrasts frames selected by AKS~\cite{aks} and SCOUT on LongVB with Qwen2-VL~\cite{Qwen2-VL} as the VLLM ($M = 400$, $\mathtt{K} = 32$) with more long and short video examples in the Supplementary material.
We observe that under a strict frame budget SCOUT tends to select the most informative (quality + diversity) set of samples over existing methods, demonstrating its effectiveness.\looseness-1
\begin{table}[t]
\caption{\textbf{Ablation Studies on SCOUT.} We evaluate the impact of different components, greedy optimization strategy in SCOUT-C, and choice of submodular functions $f$ on LongVB with Qwen2-VL as the VLLM.\looseness-1}
\label{tab:ablation}
\centering
\footnotesize
\renewcommand{\arraystretch}{0.75}
\setlength{\aboverulesep}{0.25ex}\setlength{\belowrulesep}{0.4ex}
\begin{tabular*}{\columnwidth}{@{\extracolsep{\fill}}l c}
\toprule
\textbf{Experiment Setting} & \textbf{Acc. (\%)} \\
\midrule
\multicolumn{2}{c}{\textit{\textbf{(a) Ablation on Components}}} \\ \midrule
Baseline (uniform sampling)        & 55.3 \\
+ SCOUT (single-stage)             & 59.9 \\
+ \textbf{SCOUT (coarse and fine)} & \textbf{60.3} \\
\midrule
\multicolumn{2}{c}{\textit{\textbf{(b) Ablation on Optimization Strategy}}} \\ \midrule
Uniform & 55.3 \\
Naive Greedy & 59.8 \\
\textsc{AdaptiveGreedy} ($\alpha$ = 0.4) & 60.0 \\
\textbf{\textsc{AdaptiveGreedy}} ($\alpha$ = 0.6) & \textbf{60.3} \\
\midrule
\multicolumn{2}{c}{\textit{\textbf{(c) Ablation on Submodular Functions}}} \\ \midrule
Baseline (uniform sampling) & 55.3 \\
SCOUT-FLMI ($\alpha$=0.6, $M$=400) & 59.6 \\
\textbf{SCOUT-GCMI} ($\alpha$=0.6, $M$=400) & \textbf{60.3} \\
\bottomrule
\end{tabular*}
\end{table}

\subsection{Ablations}
\label{sec:ablation}
We conduct ablations on long-video question answering task on LongVB with Qwen2-VL-7B as our VLLM and $\mathtt{K} = 32$ ($T$ for SCOUT-F). Alongside the ones below, we include ablation on additional hyperparameters and design choices in the supplementary material.\looseness-1
\vspace{-2ex}

\noindent \paragraph{Components in SCOUT} - In \cref{tab:ablation}(a) we ablate between uniform sampling, single stage submodular selection and the hierarchical selection strategy in SCOUT keeping a constant video subsampling rate of 4 fps. Note, that for single stage submodular selection (indicated as SCOUT (single stage) in \cref{tab:ablation}(a)) we employ SMI maximization between all frames in subsampled $V$ and query $Q$ to select $T$. Our results show that adopting both coarse and fine refinement in the SCOUT selection process yields better downstream performance over the single-stage or uniform sampling methods establishing the efficacy of SCOUT in modeling both relevance and coverage. Note, for both SCOUT (single-stage) and SCOUT (coarse and fine) we keep $|T| = 32$ and the choice of $f$ as Graph-Cut (see SCOUT-GCMI in \cref{tab:mi_overview}). 


\paragraph{Adaptive Greedy vs. Naive Greedy in SCOUT-C} - Naive Greedy operates under a fixed budget allowing irrelevant frames to percolate into $S_p^i$ (each partition) significantly hurting downstream performance (as shown in \cref{tab:ablation} (b) (row 2)). The \textsc{AdaptiveGreedy} (\cref{alg:inference}) strategy (row 3,4) in SCOUT-C introduces an early stopping criterion preventing irrelevant segments from being included in $S_p^i$ as shown in \cref{fig:skewedframescomparison}(b, c). This follows the diminishing marginal returns property of $f$~\cite{Nemhauser1978} which expects an exponential drop in query relevance as more and more frames are selected. Using a higher value of $\alpha$ further reduces the number of irrelevant/redundant examples in $S_p^i$ (rows 3 vs. 4) increasing compute efficiency of downstream tasks.\looseness-1

\vspace{1ex}

\begin{wraptable}{l}{0.55\textwidth}
    \vspace{-10pt} 
    \caption{Performance comparison of frame selection methods on LongVB with varying subsampling frame rates. All SCOUT variants use BLIP ITM, GCMI, $M=400$, and $\alpha=0.6$.}
    \label{tab:scout_performance}
    \centering
    \setlength{\tabcolsep}{4pt} 
    \resizebox{\linewidth}{!}{
        \begin{tabular}{@{} l c c rrrr r @{}}
            \toprule
            \multirow{2}{*}{\textbf{Method}} & \multirow{2}{*}{\textbf{FPS}} & \multirow{2}{*}{\textbf{\#Frames}} & \multicolumn{4}{c}{\textbf{Performance by Video Length (s)}} & \multirow{2}{*}{\textbf{Acc. (\%)}} \\
            \cmidrule(lr){4-7}
            & & & \textbf{8--15} & \textbf{15--60} & \textbf{180--600} & \textbf{900--3600} & \\
            \midrule
            Vanilla (Uniform) & - & 32 & \textbf{70.72} & \textbf{74.51} & 53.17 & 46.45 & 55.30 \\
            AKS (w/ BLIP)     & 1 & 32 & 63.54          & 73.20 & 58.54 & \textbf{55.32} & \underline{59.39} \\
            SCOUT (Ours)            & 1 & 32 & 61.88          & 71.90 & 59.27 & 54.61 & 59.09 \\
            SCOUT (Ours)            & 4 & 32 & 69.10          & \underline{71.90} & \textbf{59.51} & \underline{54.43} & \textbf{60.28} \\
            SCOUT (Ours)            & 5 & 32 & \underline{69.61} & 69.93 & \textbf{59.51} & 51.77 & 58.79 \\
            \bottomrule
        \end{tabular}
    }
    \vspace{-30pt} 
\end{wraptable}



\paragraph{Choice of Combinatorial function} - We vary the choice of submodular function $f$ among Graph-Cut (SCOUT-GCMI) and Facility-Location (SCOUT-FLMI) to create instances summarized in \cref{tab:mi_overview}. 
From the results obtained in \cref{tab:ablation}(c) SCOUT-GCMI stands out by demonstrating superior performance over SCOUT-FLMI. This can be attributed to the \textit{inherent modeling of both representation and diversity in Graph-Cut} over Facility-Location which primarily models representation.
Note, we did not conduct experiments on Log-Determinant based SMI functions due to its high compute requirements.\looseness-1


\paragraph{Information Bottleneck in Long-Video Understanding} - To pinpoint the core information bottleneck in Long-form VQA we vary the subsampling frame rate of $V$ between 1 and 5 fps. In \cref{tab:scout_performance} we observe that increasing the frame rate adds more fine-grained details to $T$ boosting performance on shorter videos over existing key frame sampling technique AKS (visually shown in \cref{fig:skewedframescomparison}). 
In contrast to the hierarchical subset selection framework in SCOUT, AKS adopts a single-stage approach that selects relevant frames using a heuristic bin-balancing penalty based on Ripley's K-function, treating coverage as a timestamp-based positional constraint and scoring each frame independently, with no formal theoretical guarantees.
On the other hand, long videos rely on temporally diverse frames and maximum coverage showing competitive impact to increasing frame rates. The dynamic partitioning of the input video in SCOUT-C allows us to sample videos at a higher frame rate while maintaining a comparatively low compute footprint helping in mitigating this bottleneck.

\def\filelistscout{Figures/images/frame_comparisons/VSZ8ywgGNGM_0/scout/scout_frame_001445.jpg, Figures/images/frame_comparisons/VSZ8ywgGNGM_0/scout/scout_frame_001450.jpg, Figures/images/frame_comparisons/VSZ8ywgGNGM_0/scout/scout_frame_001455.jpg, 
Figures/images/frame_comparisons/VSZ8ywgGNGM_0/scout/scout_frame_001460.jpg, Figures/images/frame_comparisons/VSZ8ywgGNGM_0/scout/scout_frame_001490.jpg, 
Figures/images/frame_comparisons/VSZ8ywgGNGM_0/scout/scout_frame_001555.jpg, Figures/images/frame_comparisons/VSZ8ywgGNGM_0/scout/scout_frame_001575.jpg 
}

\def\filelistuni{Figures/images/frame_comparisons/VSZ8ywgGNGM_0/uniform/uniform_frame_000000.jpg, Figures/images/frame_comparisons/VSZ8ywgGNGM_0/uniform/uniform_frame_000372.jpg, Figures/images/frame_comparisons/VSZ8ywgGNGM_0/uniform/uniform_frame_000744.jpg, 
Figures/images/frame_comparisons/VSZ8ywgGNGM_0/uniform/uniform_frame_001117.jpg, Figures/images/frame_comparisons/VSZ8ywgGNGM_0/uniform/uniform_frame_001489.jpg, 
Figures/images/frame_comparisons/VSZ8ywgGNGM_0/uniform/uniform_frame_001861.jpg, Figures/images/frame_comparisons/VSZ8ywgGNGM_0/uniform/uniform_frame_002234.jpg, 
Figures/images/frame_comparisons/VSZ8ywgGNGM_0/uniform/uniform_frame_002606.jpg,
Figures/images/frame_comparisons/VSZ8ywgGNGM_0/uniform/uniform_frame_002978.jpg,
Figures/images/frame_comparisons/VSZ8ywgGNGM_0/uniform/uniform_frame_003351.jpg,
Figures/images/frame_comparisons/VSZ8ywgGNGM_0/uniform/uniform_frame_003723.jpg,
Figures/images/frame_comparisons/VSZ8ywgGNGM_0/uniform/uniform_frame_004095.jpg,
Figures/images/frame_comparisons/VSZ8ywgGNGM_0/uniform/uniform_frame_004468.jpg,
Figures/images/frame_comparisons/VSZ8ywgGNGM_0/uniform/uniform_frame_004840.jpg,
Figures/images/frame_comparisons/VSZ8ywgGNGM_0/uniform/uniform_frame_005212.jpg,
Figures/images/frame_comparisons/VSZ8ywgGNGM_0/uniform/uniform_frame_005585.jpg
}

\def\filelistaks{
Figures/images/frame_comparisons/VSZ8ywgGNGM_0/aks/aks_frame_001035.jpg,
Figures/images/frame_comparisons/VSZ8ywgGNGM_0/aks/aks_frame_001081.jpg,
Figures/images/frame_comparisons/VSZ8ywgGNGM_0/aks/aks_frame_001127.jpg,
Figures/images/frame_comparisons/VSZ8ywgGNGM_0/aks/aks_frame_001173.jpg,
Figures/images/frame_comparisons/VSZ8ywgGNGM_0/aks/aks_frame_001219.jpg,
Figures/images/frame_comparisons/VSZ8ywgGNGM_0/aks/aks_frame_001449.jpg,
Figures/images/frame_comparisons/VSZ8ywgGNGM_0/aks/aks_frame_001495.jpg,
Figures/images/frame_comparisons/VSZ8ywgGNGM_0/aks/aks_frame_001541.jpg,
Figures/images/frame_comparisons/VSZ8ywgGNGM_0/aks/aks_frame_001587.jpg,
Figures/images/frame_comparisons/VSZ8ywgGNGM_0/aks/aks_frame_002714.jpg,
Figures/images/frame_comparisons/VSZ8ywgGNGM_0/aks/aks_frame_002898.jpg,
Figures/images/frame_comparisons/VSZ8ywgGNGM_0/aks/aks_frame_003979.jpg,
Figures/images/frame_comparisons/VSZ8ywgGNGM_0/aks/aks_frame_004140.jpg,
Figures/images/frame_comparisons/VSZ8ywgGNGM_0/aks/aks_frame_005382.jpg,
Figures/images/frame_comparisons/VSZ8ywgGNGM_0/aks/aks_frame_005428.jpg,
Figures/images/frame_comparisons/VSZ8ywgGNGM_0/aks/aks_frame_005497.jpg
}

\begin{wrapfigure}{R}{0.55\textwidth}   
\vspace{-8pt}                          
\centering
\setlength{\tabcolsep}{0pt}            
\begin{tabular}{>{\centering\arraybackslash}p{0.54\textwidth}}
    \scriptsize \textbf{Question :} \textit{... What is the woman holding in her hand to play with the kitten?}
    \\[2pt]
    \resizebox{0.54\textwidth}{!}{
    \includegraphics{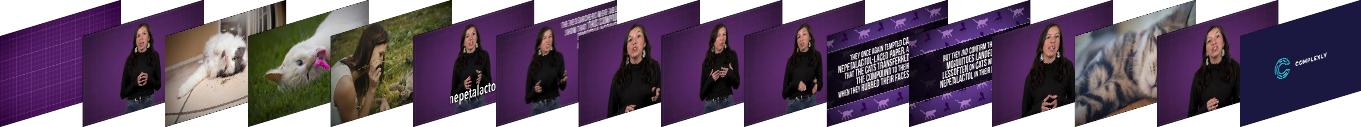}
    }
    \\[-2pt]
    \scriptsize (a) Input Video (uniformly sampled)
    \\[3pt]
    \includegraphics[width=0.54\textwidth]{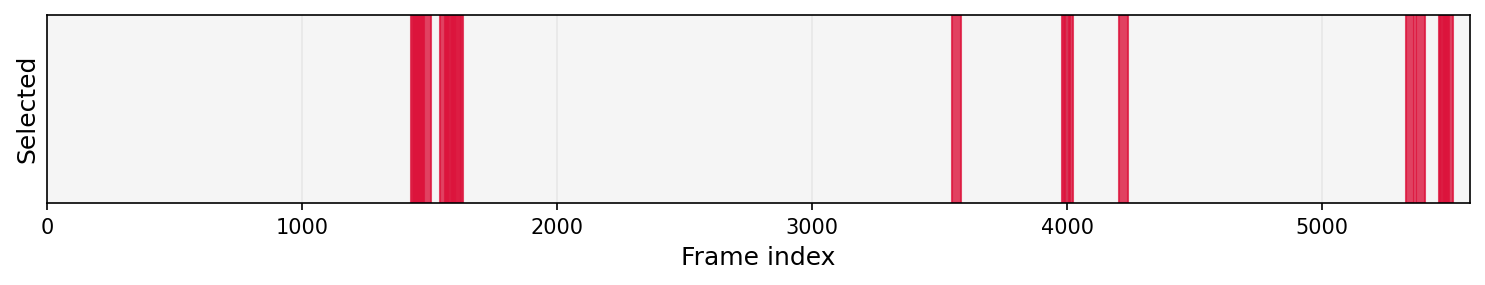}
    \\[-2pt]
    \scriptsize (b) Frames Selected By SCOUT with Naive Greedy ($T$ marked in \textcolor{Red}{Red})
    \\[3pt]
    \includegraphics[width=0.54\textwidth]{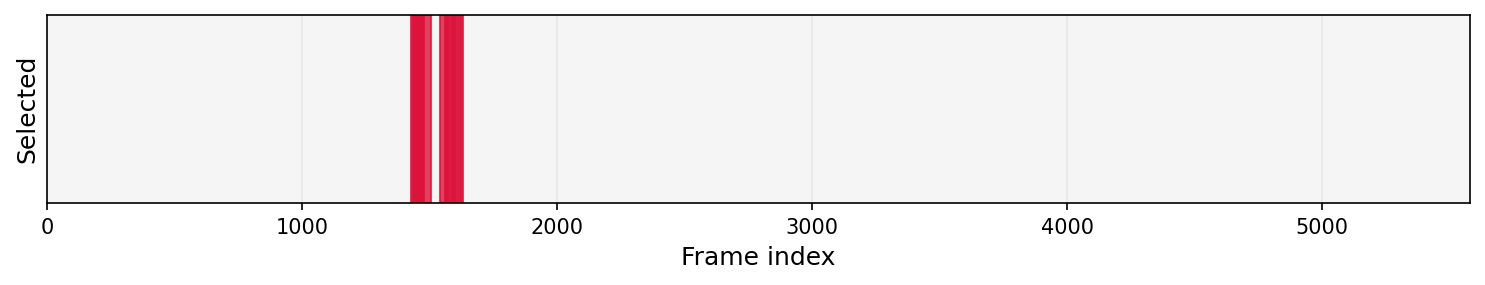}
    \\[-2pt]
    \scriptsize (c) Frames Selected By SCOUT with \textsc{AdaptiveGreedy} ($T$ marked in \textcolor{Red}{Red})
    \\[3pt]
    \resizebox{0.54\textwidth}{!}{
    \includegraphics{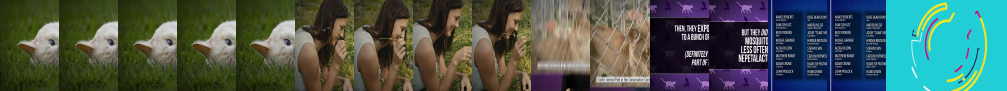}
    }
    \\[-2pt]
    \scriptsize (d) Frames selected using AKS ($|T| = 32$)
    \\[3pt]
    \resizebox{0.54\textwidth}{!}{
    \includegraphics{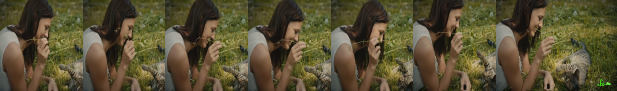}
    }
    \\[-2pt]
    \scriptsize (e) Frames selected using SCOUT ($|T| = 8$)
    \\
\end{tabular}
\captionof{figure}{\scriptsize \textbf{Selection efficiency in SCOUT}. We show that (c) \textsc{AdaptiveGreedy} captures minimal irrelevant frames over (b) Naive Greedy, while (e) SCOUT captures more query-relevant frames over (d) AKS.}
\label{fig:skewedframescomparison}
\vspace{-20pt}
\end{wrapfigure}

\vspace{-1ex}






\section{Conclusion}
In conclusion, SCOUT jointly models query-relevance and concept coverage in long video understanding tasks.
Practically, SCOUT is applied as a plug-and-play framework over any VLLM architecture to identify the most informative frames relevant to answering an input query.
The key frame selection is designed as a hierarchical approach, modeled as a novel combinatorial subset selection problem. 
This alongside the newly introduced \textsc{AdaptiveGreedy} optimization strategy overcomes the key information bottleneck allowing video subsampling at $4\times$ higher frame rates.
Our experiments shows up to 9\%, 1.56\% and 20\% performance gains over standard VLLMs on LongVB, VideoMME and LVBench benchmarks establishing SCOUT as a viable solution in long video understanding.\looseness-1


\section*{LLM Usage Statement}
We used two publicly available AI assistants, Claude (Anthropic) and GPT (OpenAI), while preparing this paper. 

\textit{Writing and Grammar} - We wrote the drafts and then asked the assistants to help us edit and reorganize them, check that the numbers in the text match our tables, and fix grammar and unclear sentences. We also asked them to critique earlier drafts the way a reviewer would. 

\textit{Implementation} - On the code side, they helped us double-check our baseline implementations and the correctness of our algorithms. We designed the method, worked out the derivations, and implemented, ran and analyzed all of the experiments. We reviewed everything the assistants contributed and take full responsibility for the paper.

{
    \small
    \bibliographystyle{ieeenat_fullname}
    \bibliography{references}
}

\clearpage
\appendix
\section{Appendix}
\subsection{Notations}
\label{app:notations}
In this section we provide key definitions of notations used in the main paper through Table \ref{tab:notations}. 
\begin{table*}[ht]
      \caption{Collection of notations used in the paper.}
      \centering
       \scalebox{0.9}{\begin{tabular}{ c | c }
            \hline
           \textbf{Symbol}  & \textbf{Description} \\
            \hline
            $V$ & Video input expressed as a set of frames. \\
            $Q$ & Text query like a question passed to the downstream LLM. \\
            $I_i$ & Image frame at index $i$ s.t. $V = \{I_1, I_2, \cdots, I_{|V|}\}$. \\
            $N_p$ & Number of Video Partitions. \\
            $P_i$ & A single video partition, s.t. $V = \{P_1, P_2, \cdots, P_{N_p}\}$. \\
            $M$ & Maximum number of frames in each partition. \\
            $N_C$ & Context window of downstream LLM. \\
            $E_V$ & The vision encoder used to encode $V$ for frame selection in SCOUT. \\
            $\theta_V$ & The parameter of the vision encoder $E_V$ used to encode $V$. \\
            $N_V$ & Maximum number of video tokens in $V$ that can be provided as input to the LLM. \\
            $E_Q$ & The language encoder used to encode $Q$ for frame selection in SCOUT. \\
            $\theta_Q$ & The parameter of the language encoder $E_Q$ used to encode $Q$. \\
            $N_Q$ & Maximum number of query tokens in $Q$ that can be provided as input to the LLM. \\
            $t_f$ & Number of visual tokens produced per frame by the VLLM's video encoder. \\
            $\mathtt{K}$ & Frame budget of SCOUT-F, $\mathtt{K} = \lfloor (N_C - N_Q)/t_f \rfloor$. \\
            $S_p$ & Combined set of frames from all partitions during SCOUT-C. \\
            $T$ & The selected set of frames after SCOUT-F. \\
            $s_{ij}$ & Similarity between frame indexed at $i \in V$ and query $j \in Q$. \\
            $f(A)$ & Submodular Information function over a set $A$. \\
            $I_{f} (A, Q)$ & Submodular Mutual information function between set $A$ and $Q$. \\
            $\alpha$ & Fraction of the submodular gain of the first selected element in $S_p^i, \forall i \in [1, N_p]$ \\
            $\kappa$ & The cutoff threshold on the SMI gain for each partition $P_i$, $\forall i \in [1, N_p]$. \\
            \hline
      \end{tabular}}\\
      \label{tab:notations}
      
\end{table*}

\subsection{Additional Explanations on Submodular Functions}
\label{app:submod}
A submodular function $f$ is a set function defined as $f: 2^{\mathcal{V}} \rightarrow \mathbb{R}$ over a ground set $\mathcal{V}$ such that it satisfies the inequality $f(A_i) + f(A_j) \geq f(A_i \cup A_j) + f(A_i \cap A_j)$ for all subsets $A_i, A_j \subseteq \mathcal{V}$. The aforementioned definition sheds light on two key properties of submodular functions which make them a key design consideration following the discussion in Sec. 3.2 of the main paper - \textbf{(1)} the submodular functions adopted in SCOUT (Graph-Cut and Facility-Location based SMI) are \textit{monotone}, and \textbf{(2)} Submodular functions \textit{obey the law of diminishing marginal returns}~\cite{iyer2015polyhedral, alt_gen_submod}.
Given a ground set $\mathcal{V} = \{A_1, A_2, \cdots, A_k, \cdots, A_n\}$ such that $|\mathcal{V}| = n$, where each set $A_k$ represents a class, a concept or a modality we can solve two problems. Maximizing a submodular function $f$ over a set $A_k$ and is known to model \textbf{diversity}~\cite{submod_diversity}. On the other hand, minimizing a submodular function $f$ over a set $A_k$ is known to model \textbf{cooperation}~\cite{submod_cooperation}.

\begin{wrapfigure}{R}{0.5\textwidth}
  \vspace{-4ex}
  \begin{center}
    \includegraphics[width=0.5\textwidth]{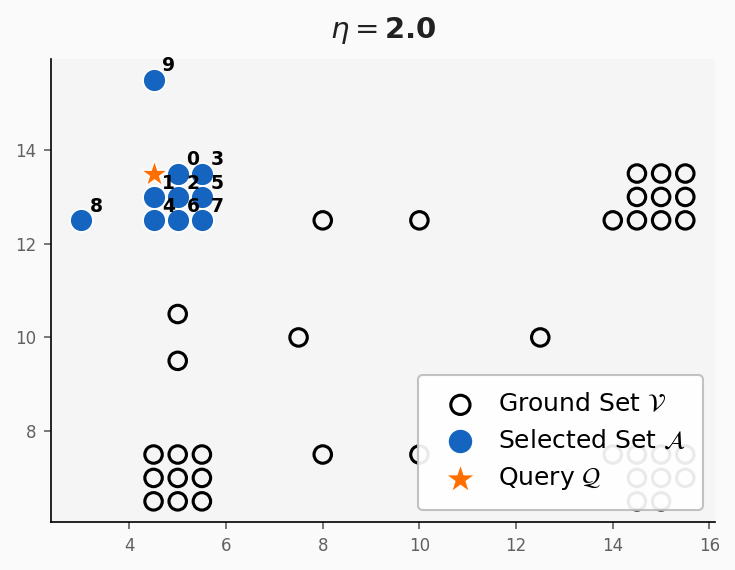}
  \end{center}
  \caption{\small \textbf{Synthetic Demonstration of SMI} showing the selected examples in \textcolor{blue}{blue} given a query shown in \textcolor{orange}{orange}. The underlying submodular function is Facility-Location and the parameter $\eta$ controls the tradeoff between query-relevance and diversity.\looseness-1}
  \vspace{-10ex}
  \label{fig:smi_vis}
\end{wrapfigure}

Specifically SCOUT adopts the Submodular Mutual Information (SMI) function. In practice, maximizing a SMI between sets $A_i$ and $A_j$ models information overlap or \textit{similarity} between them.
We show this in \cref{eq:smi}. 
\begin{align}
    I_f(A_i; A_j) = f(A_i) + f(A_j) - f(A_i \cup A_j), \qquad \forall A_i, A_j \subseteq \mathcal{V}
    \label{eq:smi}
\end{align}
When $A_j$ in \cref{eq:smi} is replaced by a predefined / mined query set $Q$, maximizing $I_f(A_i, Q)$ through greedy optimization techniques~\cite{Nemhauser1978, Mirzasoleiman2015lazierthanlazy} selects examples in $A_i \subseteq \mathcal{V}$ that are highly similar to $Q$. We demonstrate this pictorially in \cref{fig:smi_vis} where given a query $Q$ (shown in \textcolor{orange}{orange}) we mine a set $A$ (shown in \textcolor{blue}{blue}) which maximizes $I_f(A; Q)$. Here, $A \subset \mathcal{V}$ and has the maximum similarity to $Q$.
The text annotations in \cref{fig:smi_vis} indicate the ordering of each selected sample under a fixed budget $T = 10$. We can clearly observe that the most influential element (ordered 1) is the one that is closest to the query $Q$ in the embedding space.\looseness-1

\subsection{Dataset Settings}
\label{app:data_setting}
\noindent \paragraph{LongVideoBench} (aka LongVB) - The LongVB~\cite{longvideobench} dataset is a recently introduced long video understanding benchmark comprising of 3763 videos with 6678 human annotated Multiple-choice question answers.
The dataset has four categories of videos based on their duration - 8s-15s, 15s-60s, 180s-600s, 900-3600s, spanning 8s to 1hr long videos (average duration of 12 mins).
For SCOUT, we utilize the validation set of LongVB which consists of 1337 question-answer pairs. 
LongVB presents a diverse set of questions spanning reasoning, summarization, event recognition etc. demonstrating a challenging scenario for Video LLMs.\looseness-1

\noindent \paragraph{VideoMME}~\cite{videomme} - VideoMME consists of 900 videos encompasses six different domains - knowledge, Film and Television, Sports Competition, Artistic Performance, Life Record, and Multilingual. 
Based on the video length the videos are categorized short (with average duration of $\sim$80s), medium (with average duration of $\sim$500s) and long (with average duration of 2500s). 
These 900 videos are human annotated to create 2700 question-answer pairs (Multiple Choice). For evaluation of SCOUT we remove the subtitle information following evaluation protocols in AKS~\cite{aks}.

\noindent \paragraph{LVBench}~\cite{lvbench} - This dataset presents an extreme long video understanding scenario with average duration of 68 mins with a few videos going up to 4 hours. LVBench consists of 103 videos sourced from Youtube with 1549 question-answer pairs (multiple choice). The long video lengths present a challenge for VLLMs in temporal understanding scenarios. 
The benchmark covers six core capabilities including Temporal Grounding, Key Information Retrieval, Event Understanding, Entity Recognition, Summarization, and Reasoning.


\subsection{Additional Implementation Details}
\label{app:impl_details}
Continuing on the experimental setup described in Sec. 4 of the main paper we briefly provide some additional information regarding the implementation of the proposed SCOUT framework.
As discussed in Sec. 3.3 the SCOUT framework is a plug-and-play architecture that sits between an input long video (say 3600s at 2 fps) and a frozen Video LLM (VLLM) with a fixed frame budget (for Qwen2-VL-7B, $T$ = 32 frames). Our framework is built on top of the recently introduced MERV~\cite{merv} framework which presents an ensemble technique for instruction tuning of VLLMs. The MERV framework thus allows us to experiment with multiple VLLMs and a plethora of vision-language models useful in the design of SCOUT.
At first, we subsample the input video into a lower FPS. For LongVB~\cite{longvideobench} and LVBench~\cite{lvbench} we subsample them at 4 fps while VideoMME~\cite{videomme} showed better performance when subsampled at 1 fps (since most videos in VideoMME were contextual questions requiring wider coverage of video frames). We conduct ablations to determine optimal fps value for LongVB in Table 4 (main paper).
Following this we employ a multimodal foundational model containing feature extractors $E_V$ and $E_Q$ to encode the video frames and query into $v$ and $q$. Note, $v$ and $q$ are set of embeddings ($|q| = 1$ for a single query). 
Secondly, we apply SCOUT-C after dynamically partitioning the input subsampled video based on $M$. We determine $M$ through ablation in \cref{tab:abl_max_frame_seg} and set it to $M = 400$ frames for all experiments. For each partition $P_i$ we mine a subset of frames $S_p^i$ using SCOUT-C through the \textsc{AdaptiveGreedy} algorithm. For every partition roughly 60\% of irrelevant frames are discarded through \textsc{AdaptiveGreedy} and is ablated upon in \cref{tab:abl_alpha} by varying the hyper-parameter $\alpha$. 
Finally, given the fixed frame budget $K$ (we set $K = 32$ for all experiments to limit compute requirements) and the set of mined frames in SCOUT-C $S_p$, we apply SCOUT-F to extract a maximum of $K$ frames (frames with negative or zero submodular gains are dropped). 
Across all datasets and models we adopt the SCOUT-GCMI (instance of Graph-Cut) as the submodular function of choice (as determined through ablations in Table 3(c) of the main paper) since Graph-Cut models both representativeness (query-relevance in SCOUT) and diversity (coverage in SCOUT).
For the submodular maximization we adopt the same principles as released in the Submodlib~\cite{kaushal2022submodlib} library with modifications to the greedy optimization technique. 
To ensure our framework operates in competitive time budgets we create a GPU implementation of the greedy optimization technique described in Algorithm 2.

\begin{wraptable}{R}{0.55\textwidth}
    \vspace{-5ex}
    \caption{\scriptsize \textbf{Ablation on $M$ to determine the optimal choice of max. frame budget} for each partition $P_i$, $\forall i \in [1, N_p]$. Frames were subsampled at 4 fps.\looseness-1}
    \centering
    \resizebox{0.45\textwidth}{!}{
        \begin{tabular}{c|c|cc}
        \toprule
        Method & $M$ & LongVB (Acc.) \\
        \midrule
        \multirow{3}{*}{Qwen2-VL} & 40  & 59.1 \\
                                  & 200 & 59.4 \\
                                  & \textbf{400} & \textbf{60.3} \\
                                  & 800 &  59.6 \\
        \bottomrule
        \end{tabular}
    }
    \label{tab:abl_max_frame_seg}
    \vspace{-5ex}
\end{wraptable}

\subsection{Additional Results, Continued from Table 2}
In \cref{app:impl_details} we provide additional experimental results on the MERV~\cite{merv} model. MERV presents a unique architectural design combining several foundational vision-language models (4 models in particular) each with unique capabilities. MERV further aggregates the embeddings from these models to form a unique set of video tokens conditioned on the query to be passes to the downstream LLM for understanding tasks.
SCOUT adopts the framework of MERV since it allows us to conduct experiments on several vision-language models and explore their capabilities in long-video understanding tasks. This makes MERV an important benchmark for SCOUT. As shown in Table 2 of the main paper, adding SCOUT to MERV demonstrates consistent performance gains in LVBench, VideoMME and LongVB (LongVideoBench) datasets over the vanilla MERV model. Note, although MERV is a recently introduced VLLM, the relative performance numbers seems lower than previous models~\cite{llava_ov, llava_video}. This is due to the smaller training data from Video-LLaVA~\cite{video_llava} used in training the MERV model. For the SCOUT experiment all parameters discussed in Sec. 4 of the main paper were kept identical.\looseness-1 

\subsection{Ablation of maximum Frame Budget per partition $M$}
To reduce the computational overhead required to process large videos previous approaches subsample the long videos to a very low frame rate (1 fps or lower in most cases). 
This creates an information bottleneck restricting performance boosts on downstream tasks.
To facilitate experimentation at higher frame rates (4 fps in our case) we dynamically split the video into $N_p$ partitions of equal length based on the number of frames in the original video (after subsampling at a relatively higher frame rate). The hyper parameter $M$ in Algorithm 1 controls the maximum number of frames per partition. We ablate on the value of $M$ among [40, 200, 400, 800] as shown in \cref{tab:abl_max_frame_seg} to determine the best partition size in SCOUT ($M = 400$).  

\begin{wraptable}{r}{0.55\textwidth}
\caption{\scriptsize \textbf{Ablation on $\alpha$ to determine the optimal fraction of Submodular Gain} used as threshold to determine a stopping criterion in \textsc{AdaptiveGreedy} algorithm with underlying Submodular Function as SCOUT-GCMI. Frames were subsampled at 4 fps.\looseness-1}
\centering
\resizebox{0.45\textwidth}{!}{
\begin{tabular}{c|c|cc}
\toprule
Method & $\alpha$ & LongVB (Acc.) \\
\midrule
\multirow{5}{*}{Qwen2-VL} & 0.0  & 59.9 \\
                          & 0.4  & 60.1 \\
                          & 0.5 & 60.1 \\
                          & \textbf{0.6} & \textbf{60.3} \\
                          & 0.8 & 59.5 \\
\bottomrule
\end{tabular}}
\label{tab:abl_alpha}
\vspace{-2ex}
\end{wraptable}

\subsection{Ablation of Submodular Gain Threshold $\alpha$}
A key design aspect in SCOUT is the introduction of the \textsc{AdaptiveGreedy} algorithm as shown in Algorithm 2 of the main paper.
An important deviation from the Naive Greedy~\cite{Nemhauser1978} algorithm is the introduction of a relevance threshold $\kappa$ which is a fraction of the information gain of the most informative frame (always the first frame selected by \textsc{AdaptiveGreedy}) selected in $S_p^i$ from partition $P_i$. 
The absolute value of $\kappa$ is controlled by a hyper-parameter $\alpha \in [0,1]$ and is ablated upon in \cref{tab:abl_alpha}. A lower value of $\alpha$ allows more irrelevant frames to percolate into $S_p^i$ while a larger value can restrict relevant information to be selected in $S_p^i$. Thus we chose a value of $\alpha = 0.6$ as shown in \cref{tab:abl_alpha} which provides the best performance on LongVB benchmark while ensuring query-relevant frame selection in $S_p^i$.

\subsection{Ablation on Choice of Multimodal Image-Text Scoring Model}
As discussed in Sec. 4 of the main paper, we adopt the BLIP Image-Text Matching (ITM) scores in our experiments. 
Here we ablate upon several choices of multimodal models among CLIP~\cite{clip}, SeViLa~\cite{sevila} and BLIP~\cite{blip} used in SCOUT to generate a relevance score between image frames in $V$ and the query $Q$ as shown in \cref{tab:vl_ablation}.\looseness-1 
\begin{wraptable}{R}{0.55\textwidth}
    \caption{\scriptsize \textbf{Ablation on choice of Vision-Language Models} - We vary the choice of Vision-Language models between CLIP~\cite{clip}, BLIP~\cite{blip} and SeViLa~\cite{sevila} used to generate per frame query relevance scores. From this experiment BLIP ITM was chosen for all experiments.\looseness-1}
    \centering
    \resizebox{0.55\textwidth}{!}{
        \begin{tabular}{l|c|ccc}
            \toprule
            VLLM & \#Frames ($T$) & \scriptsize CLIP & \scriptsize SeViLa & \scriptsize BLIP  \\
            \midrule
            Qwen2-VL & 32 & 57.3 & 56.1 & \textbf{59.1}\\                  
            \bottomrule
        \end{tabular}
    }
    \label{tab:vl_ablation}
    \vspace{-2ex}
\end{wraptable}
For the CLIP model we compute the image and the text embedding using the pretrained CLIP model (using ViT-B) and compute the cosine similarity between them to generate the score. 
On the other hand for the BLIP ITM and the SeViLa models we directly compute the scores in the range [0, 1] using the BLIP-Large model available through the LAVIS framework. Note, for the SeViLa model we follow AKS~\cite{aks} and inject an additional prompt - "Is this a good frame can answer the question?".
Due to compute limitations we conduct experiments after subsampling the videos in LongVB to 1 fps keeping all other parameters constant. Note, the experimental results on Table 2 are reported using the BLIP ITM scores determined through this ablation experiment.

\subsection{Limitations and Future Work}
\label{app:limitations}
Although SCOUT presents a theoretically grounded hierarchical frame selection approach modeling both query-relevance and diversity we list a few limitations of our approach.
At first, due to the large diversity in question and video types, it is hard to determine a single set of hyper-parameters that provides consistent improvements over existing baselines. Additionally, parameters like $\alpha$ (information gain threshold in \textsc{AdaptiveGreedy}) and $M$ (maximum number of frames per partition) have been tuned only based on the video length and compute availability. Factors like question type, domain etc. also play a role in deciding these parameters which would be studied as future research.

\subsection{Additional Empirical Results}
\label{app:empirical_results}
\begin{figure*}[t]
    \centering
    \setlength{\tabcolsep}{0pt}
    \begin{tabular}{>{\centering\arraybackslash}p{\textwidth}}
        \scriptsize \textbf{Question :} \textit{Which character is the first to jump into the swimming pool in the video?}
        \\[2pt]
        \resizebox{\textwidth}{!}{
        \includegraphics{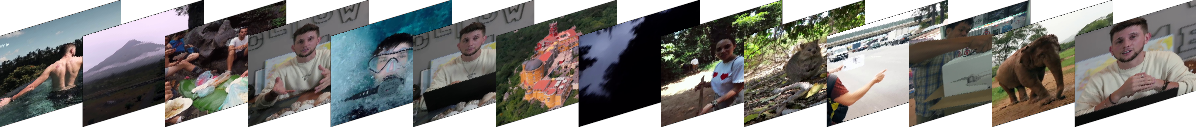}
        }
        \\[-2pt]
        \scriptsize (a) Uniformly Sampled Input Video (a subset shown for clarity)
        \\[6pt]
        
        \includegraphics[width=\textwidth]{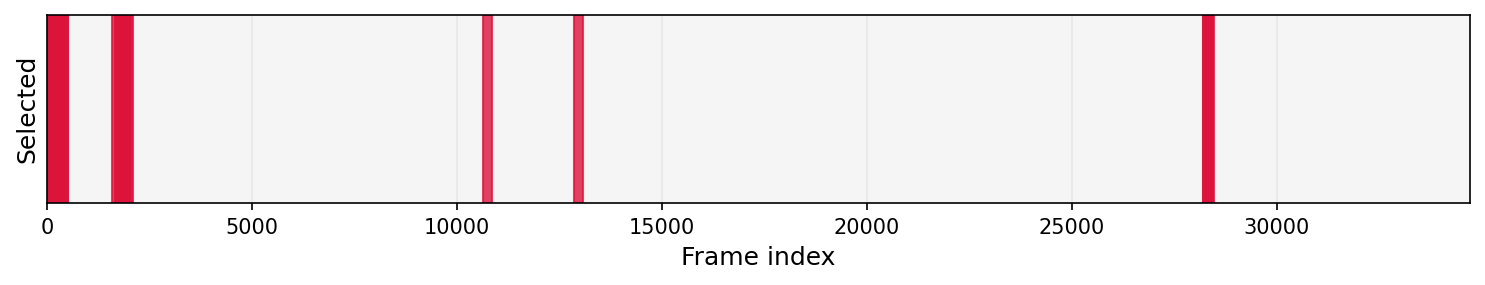}
        \\[-2pt]
        \scriptsize (c) Timestamp of Frames Selected By SCOUT ($T$ marked in \textcolor{Red}{Red}).
        \\[3pt]

        \resizebox{\textwidth}{!}{
        \includegraphics{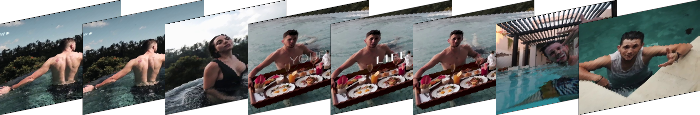}
        }
        \\[-2pt]
        \scriptsize (c) Frames Selected by SCOUT (Top 8 frames shown for clarity $|T| = 32$)
        \\[3pt]
        \scriptsize \begin{tabular}{l c}
            \textbf{Options} & \textbf{Answer} \\
            A. A woman in a red swimsuit & \\
            B. A man in black swim trunks &  \textbf{Qwen2-VL-7B} $\Rightarrow$ C \\
            C. A woman in a white swimsuit & \\
            D. A woman in a yellow swimsuit & \text{  } \textbf{Qwen2-VL-7B + SCOUT} $\Rightarrow$ B \checkmark \\
            E. A woman in a black swimsuit & \\
        \end{tabular}

    \end{tabular}
    \caption{\scriptsize Empirical result from SCOUT on a \textbf{long} video in LongVB with answers generated using Qwen2-VL-7B model.}
    \label{fig:fullwidth_frame_comparison_egA}
\end{figure*}

\begin{figure*}[h]
    \centering
    \setlength{\tabcolsep}{0pt}
    \begin{tabular}{>{\centering\arraybackslash}p{\textwidth}}
        \scriptsize \textbf{Question :} \textit{How many people in total can be seen in the video sitting at the table eating breakfast?}
        \\[2pt]
        \resizebox{\textwidth}{!}{
        \includegraphics{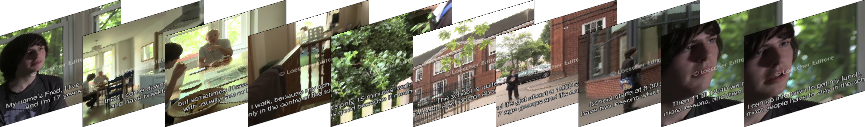}
        }
        \\[-2pt]
        \scriptsize (a) Uniformly Sampled Input Video (a subset shown for clarity)
        \\[6pt]
        
        \includegraphics[width=\textwidth]{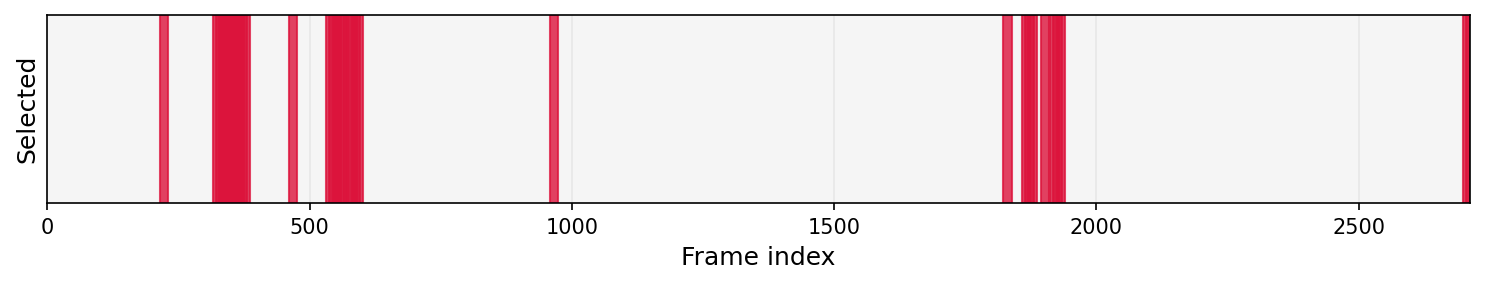}
        \\[-2pt]
        \scriptsize (c) Timestamp of Frames Selected By SCOUT ($T$ marked in \textcolor{Red}{Red}).
        \\[3pt]

        \resizebox{\textwidth}{!}{
        \includegraphics{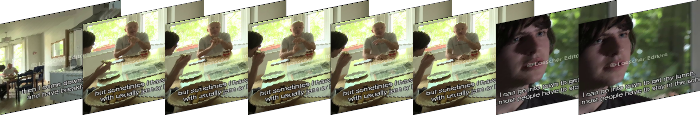}
        }
        \\[-2pt]
        \scriptsize (c) Frames Selected by SCOUT (Top 8 frames shown for clarity $|T| = 32$)
        \\[3pt]
        \scriptsize \begin{tabular}{l c}
            \textbf{Options} & \textbf{Answer} \\
            A. 2 (two)   & \\
            B. 3 (three) &  \textbf{LlaVa-Video-7B} $\Rightarrow$ A \\
            C. 1 (one)   &  \text{  } \textbf{LlaVa-Video-7B + SCOUT} $\Rightarrow$ B \checkmark\\
            D. 4 (four)  & \\
        \end{tabular}

    \end{tabular}
    \caption{\scriptsize Empirical result from SCOUT on a \textbf{short} video in VideoMME with answers generated using LlaVa-Video-7B model.}
    \label{fig:fullwidth_frame_comparison_egB}
\end{figure*}

\begin{figure*}[h]
    \centering
    \setlength{\tabcolsep}{0pt}
    \begin{tabular}{>{\centering\arraybackslash}p{\textwidth}}
        \scriptsize \textbf{Question :} \textit{How did the match in the video progress in terms of scoring, leading up to its conclusion?}
        \\[2pt]
        \resizebox{\textwidth}{!}{
        \includegraphics{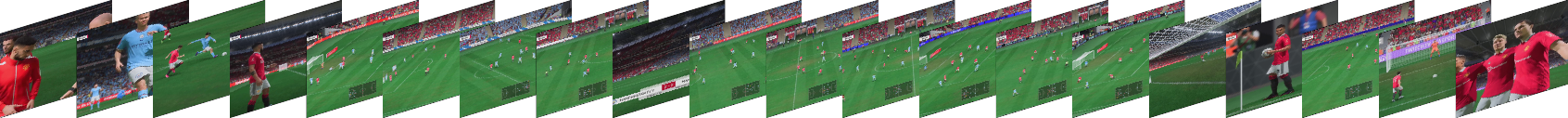}
        }
        \\[-2pt]
        \scriptsize (a) Uniformly Sampled Input Video (a subset shown for clarity)
        \\[6pt]
        
        \includegraphics[width=\textwidth]{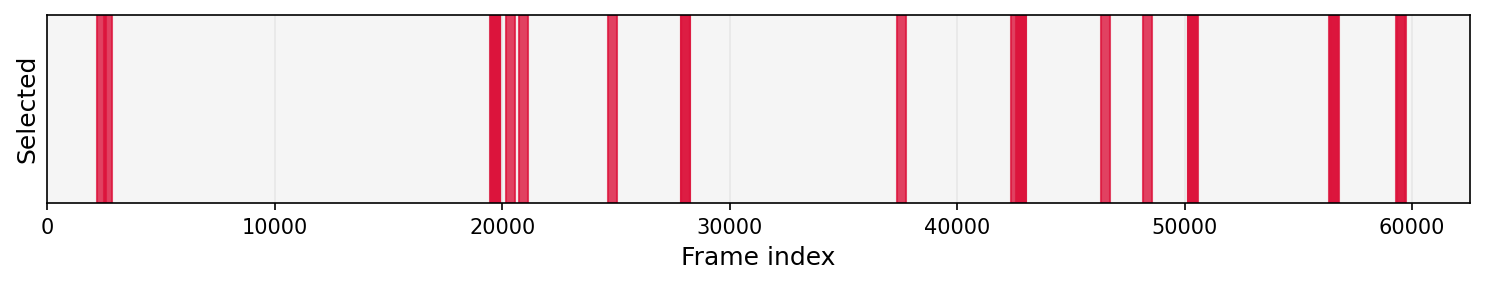}
        \\[-2pt]
        \scriptsize (c) Timestamp of Frames Selected By SCOUT ($T$ marked in \textcolor{Red}{Red}).
        \\[3pt]

        \resizebox{\textwidth}{!}{
        \includegraphics{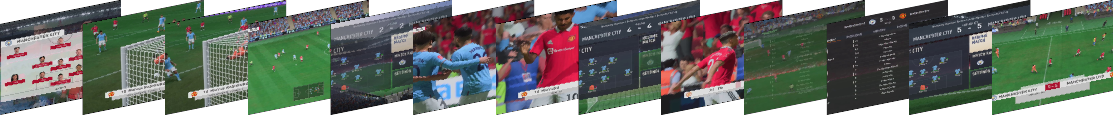}
        }
        \\[-2pt]
        \scriptsize (c) Frames Selected by SCOUT (Top-k frames shown for clarity $|T| = 32$)
        \\[3pt]
        \scriptsize \begin{tabular}{l c}
            \textbf{Options} & \textbf{Answer} \\
            A. The match was dominated by the blue team     & \\
            \text{  } throughout, ending in a straightforward win without  & \\
            \text{  } going to extra time. & \\
            B. The red team took an early lead, but the blue team  &  \textbf{LlaVa-Video-7B} $\Rightarrow$ B \\
            \text{  } caught up and maintained a steady lead, winning & \\
            \text{  } the match without needing extra time. & \text{  } \textbf{LlaVa-Video-7B + SCOUT} $\Rightarrow$ C \checkmark\\
            C. The match was closely contested, with the score tied    & \\
            \text{  } at halftime and again during the second half, ultimately & \\
            \text{  } going to extra time where the red team won by penalties. & \\
            D. The game saw an unexpected comeback by the  & \\
            \text{  } blue team in the extra time, securing a win & \\
            \text{  } through a last-minute goal. & \\
        \end{tabular}

    \end{tabular}
    \caption{\scriptsize Empirical result from SCOUT on a \textbf{long} video in VideoMME with answers generated using LlaVa-Video-7B model. To identify the video frames SCOUT looks for score and statistics cards throughout the game in contrast to match frames.}
    \label{fig:fullwidth_frame_comparison_egC}
\end{figure*}

Due to limited space in the main paper we provide additional empirical results demonstrating the efficacy of SCOUT for both short and long videos in LongVB~\cite{longvideobench} and VideoMME~\cite{videomme} datasets.
The examples encompass a needle in the haystack question on long video in \cref{fig:fullwidth_frame_comparison_egA}, a relational question involving counting of instances in \cref{fig:fullwidth_frame_comparison_egB} and a long form contextual question in \cref{fig:fullwidth_frame_comparison_egC}.\looseness-1

\def\filelistscoutegA{
Figures/images/frame_comparisons/fPLjjr8w6DU_0/scout/scout_frame_000000.jpg, Figures/images/frame_comparisons/fPLjjr8w6DU_0/scout/scout_frame_000007.jpg, 
Figures/images/frame_comparisons/fPLjjr8w6DU_0/scout/scout_frame_000049.jpg, Figures/images/frame_comparisons/fPLjjr8w6DU_0/scout/scout_frame_000175.jpg, 
Figures/images/frame_comparisons/fPLjjr8w6DU_0/scout/scout_frame_000182.jpg, Figures/images/frame_comparisons/fPLjjr8w6DU_0/scout/scout_frame_000196.jpg,
Figures/images/frame_comparisons/fPLjjr8w6DU_0/scout/scout_frame_001694.jpg,
Figures/images/frame_comparisons/fPLjjr8w6DU_0/scout/scout_frame_001855.jpg
}

\def\filelistuniegA{
Figures/images/frame_comparisons/fPLjjr8w6DU_0/uniform/uniform_frame_000000.jpg, Figures/images/frame_comparisons/fPLjjr8w6DU_0/uniform/uniform_frame_001509.jpg, Figures/images/frame_comparisons/fPLjjr8w6DU_0/uniform/uniform_frame_004529.jpg,
Figures/images/frame_comparisons/fPLjjr8w6DU_0/uniform/uniform_frame_006039.jpg, 
Figures/images/frame_comparisons/fPLjjr8w6DU_0/uniform/uniform_frame_009059.jpg, 
Figures/images/frame_comparisons/fPLjjr8w6DU_0/uniform/uniform_frame_012078.jpg, Figures/images/frame_comparisons/fPLjjr8w6DU_0/uniform/uniform_frame_015098.jpg, 
Figures/images/frame_comparisons/fPLjjr8w6DU_0/uniform/uniform_frame_018118.jpg,
Figures/images/frame_comparisons/fPLjjr8w6DU_0/uniform/uniform_frame_021138.jpg,
Figures/images/frame_comparisons/fPLjjr8w6DU_0/uniform/uniform_frame_024157.jpg,
Figures/images/frame_comparisons/fPLjjr8w6DU_0/uniform/uniform_frame_027177.jpg,
Figures/images/frame_comparisons/fPLjjr8w6DU_0/uniform/uniform_frame_030197.jpg,
Figures/images/frame_comparisons/fPLjjr8w6DU_0/uniform/uniform_frame_031707.jpg,
Figures/images/frame_comparisons/fPLjjr8w6DU_0/uniform/uniform_frame_033217.jpg
}

\def\filelistscoutegB{
Figures/images/frame_comparisons/252-2/scout/scout_frame_000372.jpg, Figures/images/frame_comparisons/252-2/scout/scout_frame_000540.jpg, 
Figures/images/frame_comparisons/252-2/scout/scout_frame_000552.jpg, Figures/images/frame_comparisons/252-2/scout/scout_frame_000564.jpg, 
Figures/images/frame_comparisons/252-2/scout/scout_frame_000588.jpg,
Figures/images/frame_comparisons/252-2/scout/scout_frame_000594.jpg, Figures/images/frame_comparisons/252-2/scout/scout_frame_001902.jpg,
Figures/images/frame_comparisons/252-2/scout/scout_frame_001932.jpg
}

\def\filelistuniegB{
Figures/images/frame_comparisons/252-2/uniform/uniform_frame_000118.jpg, Figures/images/frame_comparisons/252-2/uniform/uniform_frame_000354.jpg, Figures/images/frame_comparisons/252-2/uniform/uniform_frame_000590.jpg,
Figures/images/frame_comparisons/252-2/uniform/uniform_frame_000709.jpg, 
Figures/images/frame_comparisons/252-2/uniform/uniform_frame_000945.jpg, 
Figures/images/frame_comparisons/252-2/uniform/uniform_frame_001063.jpg, Figures/images/frame_comparisons/252-2/uniform/uniform_frame_001299.jpg, 
Figures/images/frame_comparisons/252-2/uniform/uniform_frame_001418.jpg,
Figures/images/frame_comparisons/252-2/uniform/uniform_frame_001772.jpg,
Figures/images/frame_comparisons/252-2/uniform/uniform_frame_001890.jpg
}

\def\filelistscoutegC{
Figures/images/frame_comparisons/751-3/scout/scout_frame_002660.jpg, 
Figures/images/frame_comparisons/751-3/scout/scout_frame_019677.jpg, 
Figures/images/frame_comparisons/751-3/scout/scout_frame_019698.jpg, 
Figures/images/frame_comparisons/751-3/scout/scout_frame_020937.jpg, 
Figures/images/frame_comparisons/751-3/scout/scout_frame_024843.jpg,
Figures/images/frame_comparisons/751-3/scout/scout_frame_028063.jpg, 
Figures/images/frame_comparisons/751-3/scout/scout_frame_037562.jpg,
Figures/images/frame_comparisons/751-3/scout/scout_frame_042847.jpg,
Figures/images/frame_comparisons/751-3/scout/scout_frame_046529.jpg,
Figures/images/frame_comparisons/751-3/scout/scout_frame_050337.jpg,
Figures/images/frame_comparisons/751-3/scout/scout_frame_050344.jpg,
Figures/images/frame_comparisons/751-3/scout/scout_frame_050400.jpg,
Figures/images/frame_comparisons/751-3/scout/scout_frame_056539.jpg
}

\def\filelistuniegC{
Figures/images/frame_comparisons/751-3/uniform/uniform_frame_002719.jpg, 
Figures/images/frame_comparisons/751-3/uniform/uniform_frame_005439.jpg, 
Figures/images/frame_comparisons/751-3/uniform/uniform_frame_008159.jpg,
Figures/images/frame_comparisons/751-3/uniform/uniform_frame_010879.jpg, 
Figures/images/frame_comparisons/751-3/uniform/uniform_frame_013599.jpg, 
Figures/images/frame_comparisons/751-3/uniform/uniform_frame_016318.jpg, 
Figures/images/frame_comparisons/751-3/uniform/uniform_frame_019038.jpg, 
Figures/images/frame_comparisons/751-3/uniform/uniform_frame_021758.jpg,
Figures/images/frame_comparisons/751-3/uniform/uniform_frame_024478.jpg,
Figures/images/frame_comparisons/751-3/uniform/uniform_frame_027198.jpg,
Figures/images/frame_comparisons/751-3/uniform/uniform_frame_029918.jpg,
Figures/images/frame_comparisons/751-3/uniform/uniform_frame_032637.jpg,
Figures/images/frame_comparisons/751-3/uniform/uniform_frame_035357.jpg,
Figures/images/frame_comparisons/751-3/uniform/uniform_frame_038077.jpg,
Figures/images/frame_comparisons/751-3/uniform/uniform_frame_040797.jpg,
Figures/images/frame_comparisons/751-3/uniform/uniform_frame_046237.jpg,
Figures/images/frame_comparisons/751-3/uniform/uniform_frame_051676.jpg,
Figures/images/frame_comparisons/751-3/uniform/uniform_frame_054396.jpg,
Figures/images/frame_comparisons/751-3/uniform/uniform_frame_057116.jpg,
Figures/images/frame_comparisons/751-3/uniform/uniform_frame_059836.jpg
}

\end{document}